\documentclass[10pt,twocolumn,letterpaper]{article}

\usepackage[pagenumbers]{cvpr} 
\usepackage{booktabs, multirow}
\usepackage[table]{xcolor}
\usepackage{graphicx}

\AddToShipoutPicture*{%
  \AtTextUpperLeft{%
    \put(0,\LenToUnit{20pt}){%
      \includegraphics[width=1.815in]{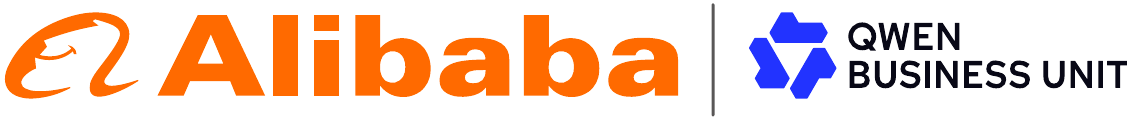}%
    }%
  }%
}

\definecolor{cvprblue}{rgb}{0.21,0.49,0.74}
\usepackage[pagebackref,breaklinks,colorlinks,allcolors=cvprblue]{hyperref}

\def\confName{CVPR}
\def\confYear{2027}

\title{CARTER: Capability-Aware Reinforcement for Tool-Efficient visual Reasoning}

\author{%
\textbf{Jingyi Wang}$^{1}$\quad \textbf{Lele Xie}$^{2}$\quad
\textbf{Song-Li Wu}$^{1}$\quad \textbf{Huining Yuan}$^{1}$\quad
\textbf{Jiyong Li}$^{2}$\\
\textbf{Zhilin Huang}$^{2}$\quad \textbf{Ziqiang Dong}$^{2*}$\quad
\textbf{Yang Yang}$^{2}$\quad \textbf{Guanjun Jiang}$^{2}$\quad
\textbf{Xiao-Ping Zhang}$^{1*}$\\[0.5em]
$^{1}$Tsinghua University\quad $^{2}$Qwen Business Unit of Alibaba\\[0.5em]
{\small\ttfamily
\{jingyi-w24@mails,xiaoping.zhang@sz\}.tsinghua.edu.cn\quad
ziqiang.dzq@alibaba-inc.com}
}

\newcommand{\algoname}{CARTER}

\begin{document}
\pagestyle{plain}

\twocolumn[{%
    \renewcommand{\twocolumn}[1][]{#1}
    \maketitle

    \begin{minipage}{\textwidth}
        \centering
        \captionsetup{hypcap=false}
        \includegraphics[width=\textwidth]{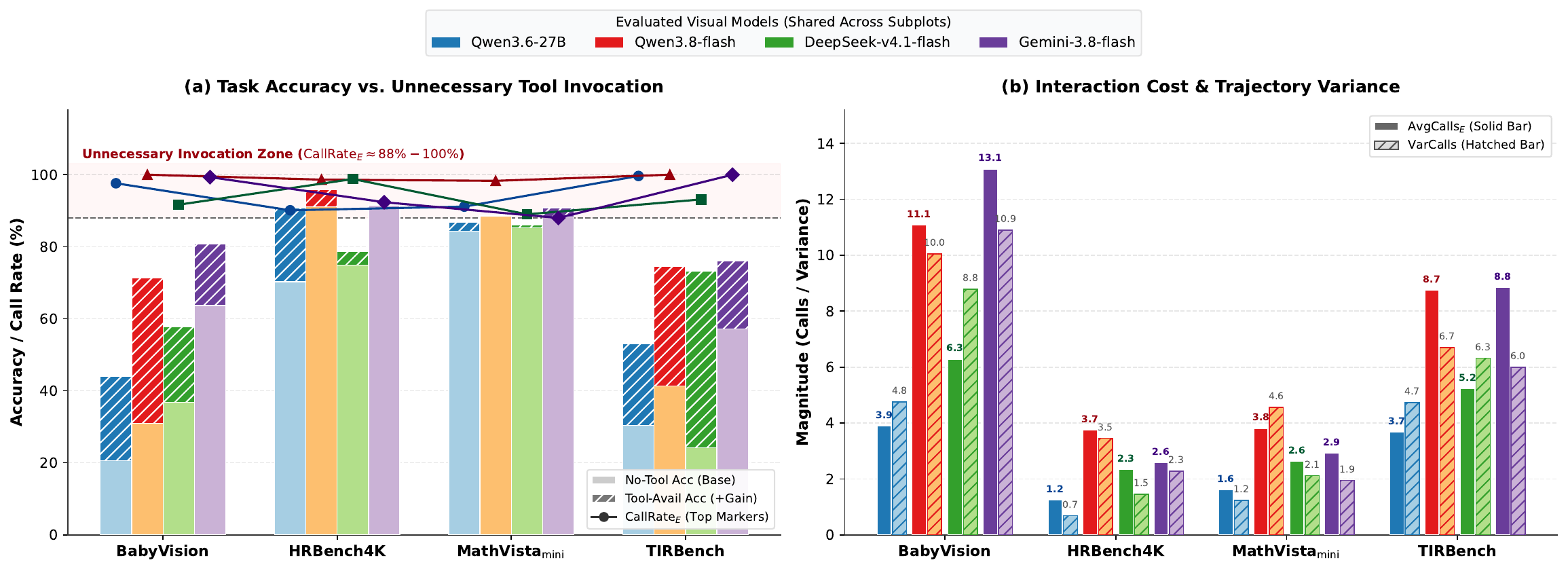}
        \captionof{figure}{\textbf{Analysis of tool invocation decisions and interaction costs.} 
    \textbf{(a)} Task accuracy under the No-Tool setting and the performance gain brought by the Tool-Available setting, overlaid with the tool invocation rate on reliably solvable questions. Across all settings, \(\mathrm{CallRate}_E\) remains consistently high, even when direct reasoning already achieves high accuracy. 
    \textbf{(b)} Mean tool calls on reliably solvable questions and call-count variance across all questions, revealing high interaction costs and trajectory variability.}
        \label{fig:tool_analysis}
    \end{minipage}
    \vspace{1em}
}]

\begingroup
\renewcommand{\thefootnote}{\fnsymbol{footnote}}
\footnotetext[1]{Corresponding Author}
\endgroup

\begin{abstract}
External tools extend the problem-solving capabilities of multimodal large language models (MLLMs) on complex visual tasks. 
However, we identify two forms of tool overuse that undermine the efficiency of agentic visual reasoning: \textbf{Unnecessary Tool Invocation}, where models invoke tools despite sufficient internal reasoning capabilities, and \textbf{Redundant Tool Interaction}, where excessive, low-yield calls inflate the cost of a reasoning trajectory. 
Our empirical analysis shows that both inefficiencies lead to avoidable interaction costs in existing visual agents. 
To address them, we propose Capability-Aware Reinforcement for Tool-Efficient visual Reasoning (CARTER), a reinforcement learning framework for selective tool invocation and efficient tool interaction. 
To reduce unnecessary tool invocation, we use a lightweight internal probe to estimate tool necessity from pre-generation hidden states and allocate direct-reasoning guidance during training while keeping tools accessible. A correctness-conditioned adherence advantage reinforces successful direct completions under guidance.
To reduce redundant tool interaction, a relative efficiency advantage favors lower-cost correct trajectories during unguided exploration, using the lowest observed cost of verified correct solutions to the same query as a reference.
Together, these mechanisms translate capability-guided exploration into learned preferences for direct completion and improve the efficiency of tool-assisted reasoning without additional guidance at inference time. 
Extensive evaluations on 12 benchmarks spanning high-resolution visual search, perceptual reasoning, and visual mathematics demonstrate that CARTER improves average task accuracy by $2.21$--$2.31$ percentage points and reduces average tool calls per query by $76.38\%$--$90.89\%$ compared with baseline methods.
\end{abstract}    
\section{Introduction}
\label{sec:intro}

Visual agents actively search image regions, manipulate visual content, and perform computations, incorporating tool-generated intermediate results into their reasoning to support fine-grained perception and complex visual problem solving~\citep{wu2024v,hu2024visual,zhang2026vipact,su2026agentvista}. However, task accuracy alone does not fully characterize whether tools are used appropriately. 
Visual agents' tool-use policies should also account for the underlying model's own problem-solving capabilities, enabling selective tool use that balances task accuracy and interaction cost~\citep {wang2026beacon}. We therefore examine two questions: whether models answer directly without tools when they can reliably do so, and whether their tool interactions advance the solution without unnecessary tool invocation. These aspects are essential to supporting correct visual reasoning at an appropriate interaction cost.

To investigate these aspects, we compare multiple open-source and closed-source visual models on four benchmarks under No-Tool and Tool-Available settings, using repeated rollouts to examine the relationship between tool-free solvability and actual tool-use behavior. Our analysis (Section~\ref{sec:anal}) reveals two forms of tool overuse. First, Unnecessary Tool Invocation: models routinely choose tool-use trajectories on questions they can reliably solve directly. Across all models and benchmarks, tool invocation rates on reliably directly solvable questions remain near or above 90\%, reaching 100\% in several settings. Second, Redundant Tool Interaction: some solution trajectories involve repeated cropping, zooming, inspection, and retries around similar image regions, accumulating costs through repetitive, low-yield interactions. These findings highlight the need to translate existing tool-free problem-solving capabilities into actual responses while improving interaction efficiency along successful tool-use trajectories.

To address these issues, we propose CARTER, a reinforcement learning framework for selective and efficient tool use.
To reduce \textbf{Unnecessary Tool Invocation}, we use a lightweight probe to estimate tool necessity from pre-generation hidden states, which encode relevant capability signals~\citep{sun2026llm}. The probe allocates direct-reasoning guidance according to prediction confidence while keeping tools available. In guided rollout groups, a correctness-conditioned adherence advantage reinforces fully completed, correct direct solutions that comply with the guidance, encouraging agents to answer directly when capable.
To reduce \textbf{Redundant Tool Interaction}, we introduce a relative tool-efficiency advantage for unguided groups. It favors lower-cost correct trajectories, using the lowest observed cost among current and historical verified correct solutions to the same query as a reference. This encourages economical tool use along successful reasoning paths.
Both auxiliary terms shape preferences among correct trajectories while preserving the original outcome reward.
These designs enable CARTER to learn when to answer directly and how to use tools efficiently, without additional direct-reasoning guidance at inference time.

We evaluate the framework on 12 benchmarks spanning high-resolution visual search, spatial and perceptual reasoning, and visual mathematics. Compared with the principal baselines, the framework improves average task accuracy while substantially reducing average tool interaction cost. Our main contributions are as follows:
\begin{itemize}
\item We analyze Unnecessary Tool Invocation and Redundant Tool Interaction in visual agents. Through paired evaluations across models and tasks, together with trajectory analysis, we reveal that models' ability to solve problems without tools is not fully reflected in tool-available settings, as tools are invoked even when unnecessary, and identify redundant, low-yield tool calls within tool-use trajectories.
\item We introduce CARTER, a reinforcement learning framework that learns when to invoke tools and how to use them efficiently through capability-guided exploration and correctness-conditioned advantage shaping. Separate incentives for direct completion and relative tool efficiency turn training-time guidance into selective, economical tool-use behavior, enabling autonomous decisions without additional direct-reasoning guidance at inference.
\item We evaluate CARTER on 12 benchmarks spanning diverse visual reasoning tasks. Compared with baseline training methods, CARTER improves average task accuracy by $2.21$--$2.31$ percentage points and reduces average tool calls per query by $76.38\%$--$90.89\%$. Further analyses validate the ability of internal capability signals to identify directly solvable questions, and component ablations show that capability-guided exploration and preferences among correct trajectories jointly improve tool-use selectivity and interaction efficiency.

\end{itemize}

\begin{figure*}[t]
    \centering  
    \hspace*{-1cm}
    \includegraphics[width=14cm]{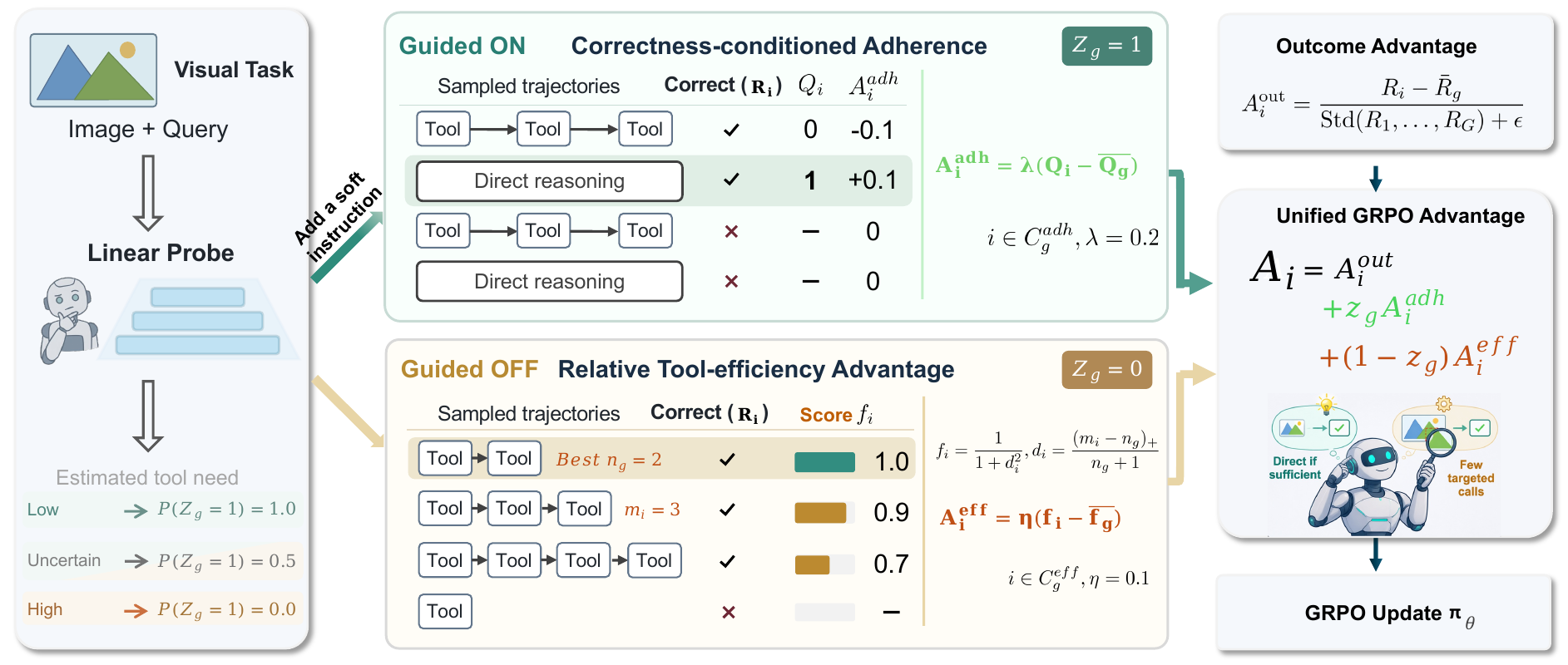}  
    \caption{\textbf{Overview of our framework.} A linear probe allocates direct-reasoning guidance based on estimated tool necessity. Guided groups reinforce correct direct solutions through an adherence advantage, while unguided groups favor correct solutions with fewer tool calls through an efficiency advantage. Both are combined with the outcome advantage for policy optimization.}
    \label{fig:mainpic}
\end{figure*}
\section{Related Work}
\label{sec:related}

\textbf{Agentic Visual Reasoning.} Multimodal large language models integrate visual interactions into textual reasoning through region search, image cropping and magnification, auxiliary visual representations, and code execution. These tools enable models to inspect details and incorporate intermediate results into reasoning~\citep{wu2024v,hu2024visual,su2026pixel,wu2026codeskill,su2025openthinkimg,wu2026activemem,zhang2026thyme,wang2026beacon}. These capabilities support fine-grained perception and complex visual reasoning. However, task accuracy alone does not establish whether tool use is appropriate: models may invoke tools on directly solvable questions or perform repetitive, low-yield interactions that increase costs without corresponding progress. We investigate these two forms of tool overuse to improve invocation selectivity and interaction efficiency.


\noindent
\textbf{Learning Selective and Efficient Tool Use.}
Existing work follows two directions. Cost-aware methods favor successful trajectories with fewer tool calls through reward or advantage shaping~\citep{wang2025acting,yan2026act,chen2026learning}. However, reweighting sampled trajectories provides limited reinforcement for direct solutions that the policy rarely explores. Adaptive methods guide exploration and invocation using sampled outcomes or teacher-estimated tool benefits~\citep{song2026codedance,wang2026adatooler,wang2026beacon}. These signals can vary across sampled groups or depend on the transferability of teacher estimates, motivating guidance grounded in the model's capability signals.
\algoname{} estimates direct solvability from pre-generation hidden states and uses this estimate to allocate direct-reasoning exploration. Verified outcomes then determine the auxiliary learning preferences: guided groups favor correct direct completions, while unguided groups favor lower-cost successful trajectories. This connects capability estimation to the discovery and reinforcement of direct solutions, while separately optimizing tool-interaction efficiency. Tools remain accessible under guidance, allowing tool-assisted solutions when capability estimates are inaccurate.

\noindent
\textbf{Internal Signals for Tool-Use Decisions.}
Research on self-assessment and hidden representations shows that models encode information about their own capabilities~\citep{kadavath2022language,burns2022discovering,li2025adaptive,wang2026grpo}, yet internal judgments of tool necessity do not always translate into appropriate invocation behavior~\citep{cheng2026model}. Recent methods use these signals to guide reasoning-mode selection and tool allocation at inference time~\citep{sun2026llm,wu2026call}. \algoname{} instead uses capability estimates to allocate exploration during training and reinforces verified correct direct responses while preserving tool access. By updating policy parameters, it turns successful guided exploration into learned invocation preferences, rather than only intervening in the generation of individual responses. To improve interaction efficiency, it further favors correct trajectories with fewer tool calls for the same query, without requiring advance estimates of individual tool-call utility.

\section{Analysis}
\label{sec:anal}
Tools can enhance the problem-solving capabilities of visual agents, but efficient tool-use policies must also align invocation decisions with actual task requirements. We examine this alignment at two levels: whether models frequently invoke tools on questions they can already solve reliably through direct reasoning, and whether their tool-use trajectories incur different interaction costs for the same question. To this end, we compare multiple visual models under no-tool and tool-available settings using a unified evaluation protocol. Beyond overall task performance, we use multiple rollouts to analyze invocation decisions and interaction costs.

\subsection{Results and Analysis}
We evaluate Gemini-3.8-flash, Qwen3.6-27B, Qwen3.8-flash, and DeepSeek-v4.1-flash on four benchmarks: BabyVision~\citep{chen2026babyvision}, HRBench4K~\citep{wang2025divide}, MathVista~\citep{lu2024mathvista}, and TIRBench~\citep{li2025tir}.

For each question, we generate four rollouts under each of two settings: No-Tool and Tool-Available. In No-Tool, models answer using the original visual input and direct reasoning. In Tool-Available, models autonomously decide whether to invoke tools. For each model, we define \(E_m\) as the set of questions answered correctly in at least three of the four No-Tool rollouts, identifying questions the model can reliably solve directly.

In addition to overall accuracy, we report three metrics to characterize tool use. \(CallRate_E\) measures the fraction of Tool-Available responses on \(E_m\) that invoke at least one tool. \(AvgCalls_E\) measures the average number of tool calls per response on this set. \(VarCalls\) computes the population variance of tool call counts across the four rollouts for each question, then averages these variances over all questions to measure variability in interaction costs for the same question.

\noindent
\textbf{Observation~1: Unnecessary Tool Invocation.} Models routinely invoke tools on questions they can reliably solve directly. As shown in Figure~\ref{fig:tool_analysis}(a), \(CallRate_E\) approaches or exceeds 90\% across all four models and benchmarks, reaching 100\% in several settings. These results highlight a clear opportunity to improve tool selection by encouraging models to answer directly when they have already demonstrated the ability to do so reliably.

\noindent
\textbf{Observation~2: Redundant Tool Interaction.} Individual reasoning trajectories contain repetitive and low-yield tool interactions. As shown in Figure~\ref{fig:tool_analysis}(b), across models and benchmarks, \(AvgCalls_E\) indicates multiple tool calls even on reliably directly solvable questions, while \(VarCalls\) reveals substantial cost variability across rollouts of the same question. Section A.6 of the supplementary material presents examples of repeated tool interactions that incur costs while making little progress toward a solution.

These findings motivate more selective tool invocation and more efficient paths to correct solutions. Accordingly, we use internal signals to guide and reinforce correct direct responses, while a relative tool-efficiency advantage preferentially reinforces successful trajectories with fewer tool calls.

\section{Method}
\label{sec:method}

\subsection{Problem Formulation and Overview}
Given a visual query $x$, we sample a group of $G$ trajectories $\mathcal{G}_g=\{\tau_i\}_{i=1}^{G}$ from policy $\pi_\theta$, where each trajectory may interleave textual reasoning with tool interactions before producing a final answer. Let $s_i\in\{0,1\}$ denote whether the final answer is correct, and let $m_i\ge0$ denote the number of tool invocations. The group-level indicator $z_g\in\{0,1\}$ specifies whether direct-reasoning guidance is applied: guided groups ($z_g=1$) receive an instruction encouraging direct solutions, whereas unguided groups ($z_g=0$) retain the original input, with tools remaining accessible in both settings. All trajectories receive the outcome reward $R_i=s_i$, yielding the group-normalized outcome advantage:
\begin{equation}
A_i^{\mathrm{out}}=
\frac{s_i-\bar{s}_g}
{\operatorname{Std}(s_1,\ldots,s_G)+\epsilon},
\qquad \epsilon=10^{-6},
\end{equation}
where $\bar{s}_g$ and $\operatorname{Std}$ denote the group mean and standard deviation of outcome scores.

As shown in Figure~\ref{fig:mainpic}, we combine capability-guided exploration with correctness-conditioned advantage shaping within GRPO to address the two forms of tool overuse identified in Section~\ref{sec:anal}. To reduce \textbf{Unnecessary Tool Invocation} (Observation~1), a lightweight internal probe allocates direct-reasoning guidance ($z_g=1$) on solvable queries (Section~\ref{subsec:Probe-Guided}), and guided groups favor completed direct solutions through an auxiliary adherence advantage (Section~\ref{subsec:Correctness-Conditioned}). To reduce \textbf{Redundant Tool Interaction} (Observation~2), unguided groups ($z_g=0$) favor economical successful paths through a relative tool-efficiency advantage (Section~\ref{subsec:Relative}). Both auxiliary terms shape policy preferences among correct trajectories while leaving the raw outcome reward $R_i=s_i$ unchanged.

\subsection{Capability-guided exploration}
\label{subsec:Probe-Guided}
Hidden states encode rich signals relevant to tool necessity~\cite{sun2026llm,cheng2026model,li2025adaptive}. We leverage a lightweight linear probe to identify promising queries for direct-reasoning exploration.

\noindent
\textbf{Tool necessity estimation.}
We supervise the probe using the tool-free performance of the supervised fine-tuned model $\pi_0$. For each probe training example, we sample eight tool-free responses from $\pi_0$, assigning label $0$ if at least one response is correct and $1$ otherwise. Before generation, we concatenate the hidden states of the final input token across all layers and train a linear classifier to predict a tool-necessity score $p_\phi(x)\in[0,1]$, where lower scores indicate stronger confidence in direct solvability. Training the classifier takes seconds on a CPU; further details are provided in Section A.2 of the supplementary material.

\noindent
\textbf{Confidence-based guidance allocation.}
We allocate guidance before generation using the probe score $p_\phi(x)$, avoiding post hoc group statistics that may fluctuate across rollouts. Queries are grouped as confidently solvable without tools, uncertain, or tool-dependent, with guidance assigned per group:
\begin{equation}
\begin{gathered}
z_g \mid x \sim \operatorname{Bernoulli}\bigl(P(z_g=1\mid x)\bigr),\\[4pt]
P(z_g=1\mid x)=
\begin{cases}
1, & p_\phi(x)\leq 10^{-2},\\
0.5, & 10^{-2}<p_\phi(x)<0.5,\\
0, & p_\phi(x)\geq 0.5.
\end{cases}
\end{gathered}
\end{equation}
Here, \(P(z_g=1\mid x)\) denotes the probability of assigning guidance to the entire rollout group; we sample \(z_g\) once per group from the corresponding Bernoulli distribution.
For queries in the intermediate range, the probe predicts tool-free solvability with lower confidence. We therefore assign guidance with probability $0.5$ to balance guided exploration of direct solutions with unguided exploration.
For guided groups ($z_g=1$), we append an advisory instruction to the final user message encouraging direct reasoning from the original visual input without tool use or code generation. Unguided groups ($z_g=0$) retain the original input.

\subsection{Correctness-conditioned adherence advantage}
\label{subsec:Correctness-Conditioned}
In guided groups, $A_i^{\mathrm{out}}$ equally rewards correct direct and tool-assisted responses. An auxiliary adherence advantage encourages the model to choose and complete direct solutions when capable.

\noindent
\textbf{Adherence preference.}
Let $\mathcal{C}_g^{\mathrm{adh}}$ contain the indices of correct trajectories ($s_i=1$) retained for training in a guided group. 
For each $i\in\mathcal{C}_g^{\mathrm{adh}}$, we set $Q_i=1$ if the trajectory terminates normally with a valid final answer, neither invokes nor attempts to invoke tools, and generates no code; otherwise, we set $Q_i=0$. When $\mathcal{C}_g^{\mathrm{adh}} \neq \varnothing$, let $\bar{Q}_g=|\mathcal{C}_g^{\mathrm{adh}}|^{-1}\sum_{j\in\mathcal{C}_g^{\mathrm{adh}}}Q_j$. The auxiliary adherence advantage is:
\begin{equation}
A_i^{\mathrm{adh}}=
\begin{cases}
\lambda(Q_i-\bar{Q}_g), & i\in\mathcal{C}_g^{\mathrm{adh}},\\
0, & i\notin\mathcal{C}_g^{\mathrm{adh}},
\end{cases}
\qquad \lambda=0.2,
\end{equation}
and $A_i^{\mathrm{adh}}=0$ if $\mathcal{C}_g^{\mathrm{adh}}$ is empty. When correct trajectories differ in adherence, centering grants compliant direct solutions a positive adjustment and other correct solutions a negative adjustment.

\subsection{Relative tool-efficiency advantage}
\label{subsec:Relative}
For unguided groups ($z_g=0$), where tool use and code execution are permitted, we introduce a relative tool-efficiency advantage that favors lower-cost trajectories among correct solutions.
This trajectory-level comparison encourages efficient tool use without requiring predictions of individual tool-call utility.

\noindent
\textbf{Successful-solution cost reference.}
Let $\mathcal{C}_g^{\mathrm{eff}}$ contain the indices of correct trajectories ($s_i=1$) retained for training that terminate normally with a valid final answer. If $\mathcal{C}_g^{\mathrm{eff}}$ is empty, the efficiency auxiliary term is zero. Otherwise, we define the empirical cost reference:
\begin{equation}
n_g=
\min\left(
\{m_j:j\in\mathcal{C}_g^{\mathrm{eff}}\}
\cup\mathcal{H}_x
\right),
\end{equation}
where $\mathcal{H}_x$ stores previously observed costs of qualified successful trajectories for query $x$. 
This yields an empirically grounded efficiency target that can be refined as cheaper verified solutions are observed.
For each $i\in\mathcal{C}_g^{\mathrm{eff}}$, the normalized excess cost and relative efficiency score are defined as:
\begin{equation}
d_i=\frac{(m_i-n_g)_+}{n_g+1},
\qquad
f_i=\frac{1}{1+d_i^2},
\end{equation}
where $(a)_+=\max(a,0)$. The denominator $n_g+1$ scales excess cost relative to the observed successful-solution cost while accommodating zero-call solutions ($n_g=0$).

\noindent
\textbf{Efficiency preference.}
For $\mathcal{C}_g^{\mathrm{eff}}\neq\varnothing$, define
$\bar{f}_g=|\mathcal{C}_g^{\mathrm{eff}}|^{-1}\sum_{j\in\mathcal{C}_g^{\mathrm{eff}}}f_j$
and
\begin{equation}
A_i^{\mathrm{eff}}=
\begin{cases}
\eta(f_i-\bar{f}_g), & i\in\mathcal{C}_g^{\mathrm{eff}},\\
0, & \text{otherwise},
\end{cases}
\qquad \eta=0.1.
\end{equation}
If $\mathcal{C}_g^{\mathrm{eff}}$ is empty, $A_i^{\mathrm{eff}}=0$.
Centering redistributes efficiency credit among qualified successes while preserving outcome rewards.
Restricting both the reference and advantage to this set prevents incorrect, incomplete, or unverifiable trajectories from earning efficiency credit through fewer tool calls.

\noindent
\textbf{Unified advantage integration.}
We augment the GRPO outcome advantage with the auxiliary preference selected for each group:
\begin{equation}
A_i=A_i^{\mathrm{out}}
+z_gA_i^{\mathrm{adh}}
+(1-z_g)A_i^{\mathrm{eff}}.
\end{equation}
Group-level routing separates adherence from efficiency supervision.
Each auxiliary term is centered within its comparison set without standard-deviation normalization, and $A_i$ is not renormalized.
Variation in the active preference provides a learning signal among qualified successes even when outcome advantages vanish ($A_i^{\mathrm{out}}=0$).
Either auxiliary term can be ablated without changing the other branch's advantage definition. The theoretical proof is provided in Section A.3 of the supplementary material.

\section{Experiments}

\label{sec:exp}
\begin{table*}[t]
\centering
\caption{\textbf{Model comparison on visual perception and understanding.} \textbf{Acc} denotes task accuracy (\%), \textbf{Call Rate} is the percentage of responses invoking at least one tool (\%), \textbf{Calls/Q} is the average number of tool calls per query across all responses, and $\textbf{Acc/Step} = \mathrm{Acc}/(1+\mathrm{Calls/Q})$ (\%). \textbf{Bold} indicates the best result per metric within each benchmark.}
\label{tab:model-perception}
\small
\setlength{\tabcolsep}{7.5pt}
\renewcommand{\arraystretch}{1.05}
\resizebox{\textwidth}{!}{%
\begin{tabular}{llccccccc}
\toprule
\multirow{1}{*}{\textbf{Model}} & \multirow{1}{*}{\textbf{Metric}}  & \textbf{V$^*$Bench} & \textbf{HRBench4K} & \textbf{HRBench8K} & \textbf{BabyVision} & \textbf{BLINK} & \textbf{RealWorldQA} & \textbf{SEED-Bench-2+} \\
\midrule
\multirow{4}{*}{Qwen3-VL-4B-Thinking} 
 & Acc (\%) $\uparrow$ & 75.92 & 71.38 & 66.63 & 13.14 & 60.55 & 52.94 & 69.52 \\
 & Call Rate (\%) $\downarrow$ & 95.29 & 87.38 & 91.50 & 92.53 & 79.43 & 99.22 & 58.63 \\
 & Calls/Q $\downarrow$ & 1.267 & 1.025 & 1.068 & 1.541 & 0.928 & 2.495 & 0.601 \\
 & Acc/Step (\%) $\uparrow$ & 33.49 & 35.25 & 32.22 & 5.17 & 31.40 & 15.15 & 43.43 \\
\midrule
\multirow{4}{*}{Qwen3-VL-8B-Thinking} 
 & Acc (\%) $\uparrow$ & 76.16 & 71.88 & 68.25 & 12.11 & 61.34 & 64.44 & 71.89 \\
 & Call Rate (\%) $\downarrow$ & 97.38 & 89.13 & 91.38 & 96.91 & 89.43 & 98.69 & 56.61 \\
 & Calls/Q $\downarrow$ & 1.780 & 1.310 & 1.368 & 1.907 & 1.400 & 2.205 & 0.661 \\
 & Acc/Step (\%) $\uparrow$ & 27.40 & 31.12 & 28.83 & 4.17 & 25.56 & 20.11 & 43.28 \\
 \midrule
\multirow{4}{*}{DeepEyesV2-7B} 
 & Acc (\%) $\uparrow$ & 81.68 & 73.50 & 66.22 & 14.43 & 51.97 & 68.76 & 70.22 \\
 & Call Rate (\%) $\downarrow$ & 98.43 & 96.72 & 90.34 & 99.48 & 94.58 & 100.00 & 99.17 \\
 & Calls/Q $\downarrow$ & 1.346 & 3.321 & 2.084 & 1.021 & 0.967 & 1.221 & 1.003 \\
 & Acc/Step (\%) $\uparrow$ & 34.82 & 17.01 & 21.47 & 7.14 & 26.42 & 30.96 & 35.07 \\

\midrule
\multirow{4}{*}{Beacon-8B} 
 & Acc (\%) $\uparrow$ & 83.77 & 78.88 & 74.25 & 11.34 & 59.34 & 66.01 & 68.77 \\
 & Call Rate (\%) $\downarrow$ & 89.01 & 81.88 & 90.00 & 99.48 & 74.64 & 85.10 & 49.32 \\
 & Calls/Q $\downarrow$ & 4.236 & 4.558 & 5.715 & 10.595 & 5.035 & 4.196 & 1.973 \\
 & Acc/Step (\%) $\uparrow$ & 16.00 & 14.19 & 11.06 & 0.98 & 9.83 & 12.70 & 23.13 \\

\midrule
\multirow{4}{*}{Pixel-Reasoner-7B} 
 & Acc (\%) $\uparrow$ & 80.63 & 71.88 & 68.00 & 11.08 & 56.44 & 71.24 & 69.48 \\
 & Call Rate (\%) $\downarrow$ & 96.86 & 91.25 & 90.25 & 93.61 & 42.82 & 86.67 & 42.34 \\
 & Calls/Q $\downarrow$ & 1.010 & 1.028 & 0.941 & 5.039 & 0.524 & 0.869 & 0.427 \\
 & Acc/Step (\%) $\uparrow$ & 40.10 & 35.45 & 35.03 & 1.83 & 37.04 & 38.11 & 48.68 \\

\midrule
\multirow{4}{*}{PyVision-7B} 
 & Acc (\%) $\uparrow$ & 80.10 & 76.63 & 70.00 & 13.66 & 53.50 & 66.67 & 69.61 \\
 & Call Rate (\%) $\downarrow$ & 94.24 & 98.13 & 93.88 & 96.39 & 98.53 & 98.69 & 98.95 \\
 & Calls/Q $\downarrow$ & 2.791 & 2.869 & 2.903 & 3.554 & 3.431 & 3.050 & 2.792 \\
 & Acc/Step (\%) $\uparrow$ & 21.13 & 19.81 & 17.94 & 3.00 & 12.07 & 16.46 & 18.36 \\

\midrule
\rowcolor{gray!10}
 & Acc (\%) $\uparrow$ & 77.49 & 79.75 & 69.25 & 16.49 & 62.02 & 72.29 & 71.54 \\
\rowcolor{gray!10}
 & Call Rate (\%) $\downarrow$ & \textbf{6.28} & \textbf{1.13} & \textbf{1.75} & \textbf{4.90} & \textbf{30.30} & \textbf{3.14} & \textbf{2.77} \\
\rowcolor{gray!10}
 & Calls/Q $\downarrow$ & \textbf{0.068} & \textbf{0.025} & \textbf{0.034} & 0.160 & \textbf{0.408} & \textbf{0.041} & \textbf{0.030} \\
\rowcolor{gray!10}
\multirow{-4}{*}{\textbf{\algoname-4B}} & Acc/Step (\%) $\uparrow$ & \textbf{72.55} & \textbf{77.80} & \textbf{66.99} & 14.22 & \textbf{44.06} & \textbf{69.47} & \textbf{69.44} \\
\midrule
\rowcolor{gray!10}
 & Acc (\%) $\uparrow$ & \textbf{91.10} & \textbf{80.13} & \textbf{77.38} & \textbf{18.30} & \textbf{63.97} & \textbf{73.20} & \textbf{73.65} \\
\rowcolor{gray!10}
 & Call Rate (\%) $\downarrow$ & 36.13 & 18.75 & 25.00 & 5.67 & 33.25 & 29.15 & 22.88 \\
\rowcolor{gray!10}
 & Calls/Q $\downarrow$ & 0.8377 & 0.8988 & 1.0738 & \textbf{0.1057} & 0.7675 & 0.9111 & 0.5318 \\
\rowcolor{gray!10}
\multirow{-4}{*}{\textbf{\algoname-8B}} & Acc/Step (\%) $\uparrow$ & 49.57 & 42.20 & 37.31 & \textbf{16.55} & 36.19 & 38.30 & 48.08 \\
\bottomrule
\end{tabular}
}

\end{table*}

\subsection{Experimental Setup}
\textbf{Training Datasets.} We collect examples from publicly available multimodal data sources, including Thyme~\cite{zhang2026thyme}, PixMo-Points~\cite{su2026pixel}, RefCOCO~\cite{chen2025revisiting}, FineVision~\cite{wiedmann2025finevision}, MMPR-Tiny~\cite{wang2025internvl3}, and UltraData~\cite{ultradata_rl_2609}. We use Qwen3.5-27B to generate and refine code-assisted reasoning trajectories, obtaining approximately 70K trajectories with correct final answers for SFT. For RL, we evaluate the resulting SFT model on the same data pool through repeated sampling and exclude questions answered correctly in every sample. The resulting RL training set contains 20K examples. Further details on data construction are provided in Section A.1 of the supplementary material.

\noindent
\textbf{Implementation Details.} We use Qwen3-VL-4B-Thinking and Qwen3-VL-8B-Thinking as the backbone. Unless otherwise specified, we use the 4B model for experimental analyses and ablation studies. During SFT, we train for three epochs using the Adam optimizer with a batch size of 128. The learning rate increases to a peak of \(1\times10^{-5}\) during warmup and subsequently follows a cosine decay schedule. During RL, we sample \(G=8\) trajectories per prompt and use a training batch size of 256. The learning rate is fixed at \(1\times10^{-6}\), and the KL penalty coefficient is set to zero. The maximum response length per turn is capped at 15,000 tokens to support complex reasoning and multiple rounds of tool interaction. At evaluation time, we generate four rollouts for each original query without direct-reasoning guidance to assess the learned tool-use behavior.

\noindent
\textbf{Evaluation Baselines.} We conduct comparisons at both the model and training algorithm levels. 
Model-level baselines include DeepEyesV2~\cite{hong2026deepeyesv2}, Beacon~\cite{wang2026beacon}, PixelReasoner~\cite{su2026pixel}, PyVision~\cite{zhao2026pyvision}, and the original Qwen3-VL-4B-Thinking and Qwen3-VL-8B-Thinking models~\cite{bai2025qwen3}. At the algorithm level, we compare against different training algorithms (e.g., GRPO~\cite{shao2024deepseekmath}, HDPO~\cite{yan2026act}) to assess task performance and tool-use efficiency. 

\noindent
\textbf{Benchmarks.} We evaluate our method across 12 benchmarks spanning two domains: 
(1) Visual Perception \& Understanding, including V*Bench~\cite{wu2024v}, HRBench4K~\cite{wang2025divide}, HRBench8K~\cite{wang2025divide}, BabyVision~\cite{chen2026babyvision}, BLINK~\cite{fu2024blink}, RealWorldQA~\cite{xai2024realworldqa}, and SEED-Bench-2-Plus~\cite{li2024seed}; 
and (2) Mathematical, Logical \& Compositional Reasoning, including MathVerse-MINI~\cite{zhang2024mathverse}, MathVision-MINI~\cite{wang2024measuring}, MathVista-MINI~\cite{lu2024mathvista}, WeMath~\cite{qiao2025we}, and TIR-Bench~\cite{li2025tir}.

\subsection{Main Results}
\label{sec:main-results}
Tables~\ref{tab:model-perception} and~\ref{tab:model-reasoning} present the model-level comparisons. Our method achieves the highest $\mathrm{Acc/Step}$ across all 12 benchmarks. At the algorithm level, our method improves average task accuracy while substantially reducing average tool calls per question compared with other tool-use algorithms. The complete algorithm-level comparison is provided in Section A.4 of the supplementary material.

\begin{table*}[t]
\centering
\caption{\textbf{Model comparison on mathematical, logical, and compositional visual reasoning.} Metrics and formatting follow Table~\ref{tab:model-perception}.}
\label{tab:model-reasoning}
\small
\setlength{\tabcolsep}{9.5pt}
\renewcommand{\arraystretch}{1.05}
\resizebox{0.9\textwidth}{!}{%
\begin{tabular}{llccccc}
\toprule
\multirow{1}{*}{\textbf{Model}} & \multirow{1}{*}{\textbf{Metric}} & \textbf{MathVerse$_{\mathrm{mini}}$} & \textbf{MathVision$_{\mathrm{mini}}$} & \textbf{MathVista$_{\mathrm{mini}}$} & \textbf{WeMath} & \textbf{TIR-Bench} \\
\midrule
\multirow{4}{*}{Qwen3-VL-4B-Thinking}
 & Acc (\%) $\uparrow$ & 67.51 & 49.97 & 76.10 & 61.43 & 22.06 \\
 & Call Rate (\%) $\downarrow$ & 82.69 & 88.16 & 97.10 & 95.29 & 92.26 \\
 & Calls/Q $\downarrow$ & 0.842 & 1.118 & 1.005 & 1.001 & \textbf{1.242} \\
 & Acc/Step (\%) $\uparrow$ & 36.64 & 23.59 & 37.96 & 30.71 & 9.84 \\
\midrule
\multirow{4}{*}{Qwen3-VL-8B-Thinking}
 & Acc (\%) $\uparrow$ & 68.20 & 55.26 & 76.30 & 67.00 & 22.53 \\
 & Call Rate (\%) $\downarrow$ & 66.65 & 88.82 & 86.70 & 82.24 & 92.76 \\
 & Calls/Q $\downarrow$ & 0.687 & 1.095 & 1.057 & 1.134 & 1.835 \\
 & Acc/Step (\%) $\uparrow$ & 40.42 & 26.37 & 37.09 & 31.40 & 7.95 \\

\midrule
\multirow{4}{*}{DeepEyesV2-7B}
 & Acc (\%) $\uparrow$ & 50.15 & 30.26 & 70.00 & 35.05 & 17.10 \\
 & Call Rate (\%) $\downarrow$ & 99.16 & 96.05 & 99.20 & 99.43 & 85.19 \\
 & Calls/Q $\downarrow$ & 1.364 & 1.155 & 1.126 & 1.197 & 1.394 \\
 & Acc/Step (\%) $\uparrow$ & 21.21 & 14.05 & 32.93 & 15.96 & 7.14 \\

\midrule
\multirow{4}{*}{Beacon-8B}
 & Acc (\%) $\uparrow$ & 52.94 & 38.16 & 72.20 & 40.95 & 20.05 \\
 & Call Rate (\%) $\downarrow$ & 86.93 & 70.72 & 80.40 & 65.69 & 97.04 \\
 & Calls/Q $\downarrow$ & 3.871 & 7.612 & 3.483 & 3.422 & 10.361 \\
 & Acc/Step (\%) $\uparrow$ & 10.87 & 4.43 & 16.11 & 9.26 & 1.76 \\

\midrule
\multirow{4}{*}{Pixel-Reasoner-7B}
 & Acc (\%) $\uparrow$ & 47.21 & 26.64 & 71.00 & 38.95 & 17.41 \\
 & Call Rate (\%) $\downarrow$ & 2.03 & 8.22 & 25.50 & 8.68 & 70.29 \\
 & Calls/Q $\downarrow$ & 0.022 & 0.092 & 0.258 & 0.088 & 2.310 \\
 & Acc/Step (\%) $\uparrow$ & 46.19 & 24.40 & 56.44 & 35.80 & 5.26 \\

\midrule
\multirow{4}{*}{PyVision-7B}
 & Acc (\%) $\uparrow$ & 46.83 & 26.97 & 66.60 & 41.71 & 19.15 \\
 & Call Rate (\%) $\downarrow$ & 97.89 & 96.38 & 97.90 & 99.25 & 98.27 \\
 & Calls/Q $\downarrow$ & 2.810 & 3.260 & 3.072 & 3.102 & 4.157 \\
 & Acc/Step (\%) $\uparrow$ & 12.29 & 6.33 & 16.36 & 10.17 & 3.71 \\

\midrule

\rowcolor{gray!10}
 & Acc (\%) $\uparrow$ & 69.09 & 50.99 & 80.10 & 66.67 & 37.75 \\
\rowcolor{gray!10}
 & Call Rate (\%) $\downarrow$ & \textbf{0.00} & \textbf{0.00} & \textbf{5.30} & \textbf{0.00} & \textbf{60.33} \\
\rowcolor{gray!10}
 & Calls/Q $\downarrow$ & \textbf{0.000} & \textbf{0.000} & \textbf{0.081} & \textbf{0.000} & 1.370 \\
\rowcolor{gray!10}
\multirow{-4}{*}{\textbf{\algoname-4B}} & Acc/Step (\%) $\uparrow$ & 69.09 & 50.99 & \textbf{74.10} & 66.67 & \textbf{15.93} \\
\midrule
\rowcolor{gray!10}
 & Acc (\%) $\uparrow$ & \textbf{71.35} & \textbf{58.88} & \textbf{80.70} & \textbf{68.00} & \textbf{41.09} \\
\rowcolor{gray!10}
 & Call Rate (\%) $\downarrow$ & \textbf{0.00} & \textbf{0.00} & 13.60 & \textbf{0.00} & 63.83 \\
\rowcolor{gray!10}
 & Calls/Q $\downarrow$ & \textbf{0.000} & \textbf{0.000} & 0.196 & \textbf{0.000} & 1.605 \\
\rowcolor{gray!10}
\multirow{-4}{*}{\textbf{\algoname-8B}} & Acc/Step (\%) $\uparrow$ & \textbf{71.35} & \textbf{58.88} & 67.47 & \textbf{68.00} & 15.77 \\
\bottomrule
\end{tabular}
}

\end{table*}

\subsection{Experimental Analysis}

\subsubsection{Probe Reliability}
We evaluate the alignment between the probe's tool-necessity score $p_\phi(x)$ and the model's tool-free solvability on held-out training queries. Using the SFT model $\pi_0$, we sample eight tool-free responses per query and retain fully scored examples. Let $k$ denote the number of correct responses per query. Queries with $k=0$ have no correct responses and are categorized as \emph{tool-requiring}, whereas queries with $k \ge 4$ are categorized as \emph{tool-free solvable}.

As shown in Table~\ref{tab:probe-reliability}, under the criterion $k \ge 4$, the probe achieves an AUROC of $0.8624$ and a balanced accuracy of $81.06\%$ at the threshold $p_\phi(x)=0.5$. Notably, $96.19\%$ of tool-free solvable queries receive scores of $p_\phi(x)< 0.5$ and are thus correctly identified, validating the probe's reliability in estimating tool necessity. Furthermore, as the tool-free solvable criterion tightens from $k \ge 4$ to $k = 8$, the AUROC increases monotonically to $0.9036$. This indicates that as the divergence in tool-free solvability between the two groups becomes more pronounced, the probe establishes an increasingly sharp boundary in its tool-necessity scores.


\begin{table}[htbp]
\centering
\caption{
\textbf{Probe performance across tool-free solvability criteria.}
$k$ denotes the number of correct answers across eight tool-free
rollouts. Only queries with eight scored rollouts are included.
Each row compares tool-free solvable queries satisfying the stated
criterion with tool-requiring queries ($k=0$); all other queries
are excluded.
Balanced Acc.~@0.5 is the mean of the recall rates for the
tool-free solvable and tool-requiring classes, reported as a
percentage, using $p_\phi(x)\geq 0.5$ to predict tool-requiring
queries.
}
\label{tab:probe-reliability}
\small
\setlength{\tabcolsep}{4pt}
\renewcommand{\arraystretch}{1.1}
\resizebox{\columnwidth}{!}{%
\begin{tabular}{llrrr}
\toprule
\shortstack[l]{\textbf{\# Tool-Free Solvable}\\\textbf{(criterion)}}
&
\shortstack[l]{\textbf{\# Tool-Requiring}\\\textbf{(criterion)}}
&
\shortstack[l]{\textbf{\# Eval.}\\\textbf{Queries}}
&
\textbf{AUROC} $\uparrow$
&
\shortstack[r]{\textbf{Balanced Acc.}\\\textbf{@0.5 (\%)}} $\uparrow$
\\
\midrule
9,354 ($k \geq 4$) & 6,285 ($k=0$) & 15,639 & 0.8624 & 81.06 \\
7,184 ($k \geq 5$) & 6,285 ($k=0$) & 13,469 & 0.8735 & 81.78 \\
5,211 ($k \geq 6$) & 6,285 ($k=0$) & 11,496 & 0.8833 & 82.15 \\
3,388 ($k \geq 7$) & 6,285 ($k=0$) & 9,673  & 0.8939 & 82.50 \\
1,584 ($k = 8$)   & 6,285 ($k=0$) & 7,869  & \textbf{0.9036} & 82.61 \\
\bottomrule
\end{tabular}%
}
\end{table}

\subsubsection{Tool Effectiveness}
\begin{figure*}[t]
\centering
\includegraphics[width=0.98\textwidth]{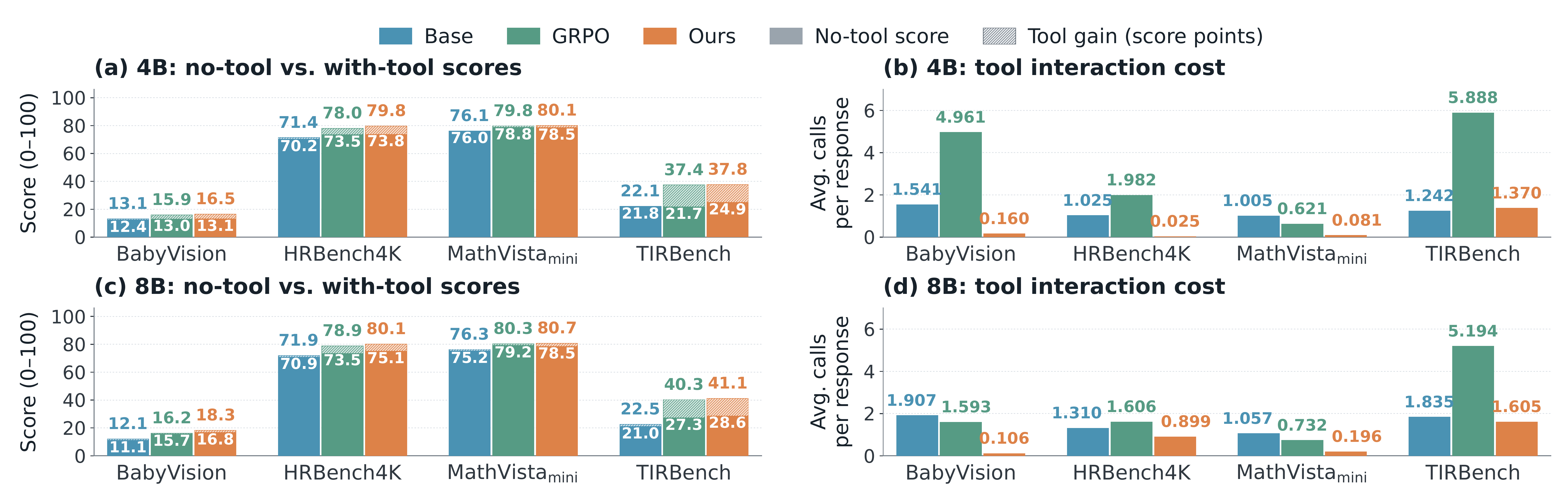} 
\caption{
\textbf{Comparison of task performance and tool interaction cost.} 
\textbf{(a, c)} Accuracy under tool-free and tool-available settings. Solid bar segments show tool-free accuracy, and hatched segments show the additional accuracy gained from tool access.
\textbf{(b, d)} Average tool calls across all responses. CARTER gains accuracy from tool access and reduces overall calls compared with Base and GRPO.
}
\label{fig:tool_effectiveness}
\end{figure*}

Figure~\ref{fig:tool_effectiveness} compares task accuracy and tool interaction costs under \emph{tool-free} and \emph{tool-available} settings. Overall, \algoname{} achieves higher \emph{tool-available} accuracy than Base and GRPO across both model scales. Summed over the four benchmarks and both scales, its total tool calls are approximately $47.4\%$ and $76.6\%$ lower than those of Base and GRPO, respectively. Tool access also consistently improves accuracy over \algoname{}'s own \emph{tool-free} baseline. These results support the effectiveness of the learned tool-use policy, which retains the benefits of tool-assisted reasoning while improving task accuracy and lowering overall interaction costs.


\subsection{Ablation Study}
\label{subsec:ablation}
Table~\ref{tab:ablation} reports ablations of capability-guided exploration (CG), relative tool-efficiency advantage (EA), and correctness-conditioned adherence advantage (AA), with results averaged over four diagnostic benchmarks. The full method achieves the highest average accuracy and $\mathrm{Acc/Step}$, together with the lowest tool invocation rate and interaction cost. Complete ablation results are provided in Section A.5 of the supplementary material.

\noindent
\textbf{Capability-guided exploration.} Compared with \textit{global efficiency advantage}, \textit{w/o adherence advantage} adds guidance and applies the relative tool-efficiency advantage only to unguided groups. This improves accuracy from $52.14\%$ to $53.00\%$ at comparable interaction cost, supporting the effectiveness of capability-guided exploration.

\noindent
\textbf{Adherence advantage.} Compared with \textit{w/o adherence advantage}, adding the correctness-conditioned adherence advantage reduces Call Rate from $88.60\%$ to $17.91\%$ while improving accuracy. It reinforces correct direct completions in guided groups, turning direct-reasoning exploration into a learned preference for tool-free solutions.

\noindent
\textbf{Relative tool-efficiency advantage.} Compared \textit{with w/o efficiency advantage}, adding the relative tool-efficiency advantage reduces Calls/Q from $1.043$ to $0.409$ while improving accuracy. It improves interaction efficiency by favoring lower-cost verified correct trajectories in unguided groups.

\noindent
\textbf{Learned guidance allocation.} \textit{RandomProbe} retains the correctness-conditioned adherence advantage and relative tool-efficiency advantage but replaces learned routing with random guidance assignments. Compared with our full algorithm, it increases Calls/Q from $0.409$ to $2.574$ while reducing accuracy, supporting the use of internal capability signals to allocate exploration.

\begin{table}[t]
\centering
\caption{\textbf{Ablation study of key framework components.} Metrics are averaged across four diagnostic benchmarks: BabyVision, HRBench4K, MathVista$_{\mathrm{mini}}$, and TIR-Bench. \textbf{Acc.} denotes the average task accuracy (\%). $\diamond$ denotes replacing learned probe-based routing with random assignments. CG, EA, and AA denote capability-guided exploration, relative tool-efficiency advantage, and correctness-conditioned adherence advantage, respectively.}
\label{tab:ablation}
\small
\setlength{\tabcolsep}{3.1pt} 
\renewcommand{\arraystretch}{1.1}
\resizebox{\columnwidth}{!}{%
\begin{tabular}{lcccccrrrr}
\toprule
\multirow{1}{*}{\textbf{Configuration}} & \multirow{1}{*}{\textbf{SFT}} & \multirow{1}{*}{\textbf{GRPO}} & \textbf{CG} & \textbf{EA} & \textbf{AA} & \multicolumn{1}{c}{\textbf{Acc.}} & \multicolumn{1}{c}{\textbf{Call Rate}} & \multicolumn{1}{c}{\textbf{Calls/Q}} & \multicolumn{1}{c}{\textbf{Acc/Step}} \\
\midrule
SFT & $\checkmark$ & & & & & 51.51 & 60.15 & 2.117 & 16.53 \\
SFT + GRPO & $\checkmark$ & $\checkmark$ & & & & 52.78 & 80.08 & 3.363 & 12.10 \\
Global efficiency advantage & $\checkmark$ & $\checkmark$ & & $\checkmark$ & & 52.14 & 87.25 & 2.941 & 13.23 \\
w/o adherence advantage & $\checkmark$ & $\checkmark$ & $\checkmark$ & $\checkmark$ & & 53.00 & 88.60 & 3.074 & 13.01 \\
w/o efficiency advantage & $\checkmark$ & $\checkmark$ & $\checkmark$ & & $\checkmark$ & 52.41 & 35.28 & 1.043 & 25.65 \\
RandomProbe & $\checkmark$ & $\checkmark$ & $\diamond$ & $\checkmark$ & $\checkmark$ & 52.13 & 64.04 & 2.574 & 14.59 \\
\midrule
\rowcolor{gray!10}
\textbf{CARTER (full)} & $\checkmark$ & $\checkmark$ & $\checkmark$ & $\checkmark$ & $\checkmark$ & \textbf{53.52} & \textbf{17.91} & \textbf{0.409} & \textbf{37.99} \\
\bottomrule
\end{tabular}
}
\end{table}


\section{Conclusion}
In this work, we examine agentic visual reasoning through two forms of tool overuse: Unnecessary Tool Invocation and Redundant Tool Interaction, characterizing whether models invoke tools on problems they can reliably solve directly and whether their tool-use trajectories incur avoidable interaction costs.
Our systematic empirical analysis reveals that existing visual agents frequently resort to tools despite sufficient direct reasoning capabilities and exhibit substantial interaction overhead and cost variability.
Motivated by these findings, we propose CARTER, a capability-aware reinforcement learning framework for selective and efficient tool use.
To reduce unnecessary tool invocation, a lightweight internal probe allocates direct-reasoning guidance with tools remaining available, and a correctness-conditioned adherence advantage reinforces successful direct completions under guidance.
To reduce redundant tool interaction, a relative tool-efficiency advantage favors lower-cost correct trajectories during unguided exploration, using the lowest observed cost of verified correct solutions to the same query as a reference.
Extensive experiments across diverse visual perception and reasoning benchmarks demonstrate strong performance at both the model and algorithm levels.
Across 12 benchmarks, CARTER improves average task accuracy by $2.21$--$2.31$ percentage points and reduces average tool invocation rates and calls per query by $83.30\%$--$86.52\%$ and $76.38\%$--$90.89\%$, compared with baseline training algorithms.
\section*{LLM Usage Statement}
Large language models (LLMs) were used to generate and refine training trajectories and to assist with manuscript editing. We have manually reviewed the LLM-assisted revisions to ensure consistency with our technical claims and reported results, and we take full responsibility for the final manuscript.
{
    \small
    \bibliographystyle{ieeenat_fullname}
    \bibliography{main}

@String(CVPR= {IEEE Conf. Comput. Vis. Pattern Recog.})

@String(AAAI = {AAAI})

@String(CVPRW= {IEEE Conf. Comput. Vis. Pattern Recog. Worksh.})

@String(CVPR  = {CVPR})

@String(CVPRW= {CVPRW})

@inproceedings{wu2024v,
  title={V*: Guided visual search as a core mechanism in multimodal llms},
  author={Wu, Penghao and Xie, Saining},
  booktitle={2024 IEEE/CVF Conference on Computer Vision and Pattern Recognition (CVPR)},
  pages={13084--13094},
  year={2024},
  organization={IEEE}
}

@article{hu2024visual,
  title={Visual sketchpad: Sketching as a visual chain of thought for multimodal language models},
  author={Hu, Yushi and Shi, Weijia and Fu, Xingyu and Roth, Dan and Ostendorf, Mari and Zettlemoyer, Luke and Smith, Noah A and Krishna, Ranjay},
  journal={Advances in Neural Information Processing Systems},
  volume={37},
  pages={139348--139379},
  year={2024}
}

@article{su2026pixel,
  title={Pixel reasoner: Incentivizing pixel space reasoning via curiosity-driven reinforcement learning},
  author={Su, Alex and Wang, Haozhe and Ren, Weiming and Lin, Fangzhen and Chen, Wenhu},
  journal={Advances in Neural Information Processing Systems},
  volume={38},
  pages={8222--8251},
  year={2026}
}

@article{su2025openthinkimg,
  title={Openthinkimg: Learning to think with images via visual tool reinforcement learning},
  author={Su, Zhaochen and Li, Linjie and Song, Mingyang and Hao, Yunzhuo and Yang, Zhengyuan and Zhang, Jun and Chen, Guanjie and Gu, Jiawei and Li, Juntao and Qu, Xiaoye and others},
  journal={arXiv preprint arXiv:2505.08617},
  year={2025}
}

@inproceedings{zhang2026thyme,
  title={{Thyme}: Think Beyond Images},
  author={Zhang, Yi-Fan and Lu, Xingyu and Yin, Shukang and Fu, Chaoyou and Chen, Wei and Hu, Xiao and Wen, Bin and Jiang, Kaiyu and Liu, Changyi and Zhang, Tianke and Fan, Haonan and Chen, Kaibing and Chen, Jiankang and Ding, Haojie and Tang, Kaiyu and Zhang, Zhang and Wang, Liang and Yang, Fan and Gao, Tingting and Zhou, Guorui},
  booktitle={International Conference on Learning Representations},
  year={2026}
}

@article{chen2026learning,
  title={Learning When Not to Act: Mitigating Tool Abuse in Agentic Reinforcement Learning},
  author={Chen, Liuji and Tang, Dianxing and Shi, Xing and Chen, Dingshuo and Liu, Qiang and Wu, Shu and Wang, Liang},
  journal={arXiv preprint arXiv:2606.02132},
  year={2026}
}

@article{wang2025acting,
  title={Acting less is reasoning more! teaching model to act efficiently},
  author={Wang, Hongru and Qian, Cheng and Zhong, Wanjun and Chen, Xiusi and Qiu, Jiahao and Huang, Shijue and Jin, Bowen and Wang, Mengdi and Wong, Kam-Fai and Ji, Heng},
  journal={arXiv preprint arXiv:2504.14870},
  year={2025}
}

@misc{ultradata_rl_2609,
  title        = {UltraData-RL-2609},
  author       = {MiniCPM Team},
  year         = {2026},
  publisher    = {Hugging Face},
  howpublished = {\url{https://huggingface.co/datasets/openbmb/UltraData-RL-2609}}
}

@article{wang2025internvl3,
  title={Internvl3. 5: Advancing open-source multimodal models in versatility, reasoning, and efficiency},
  author={Wang, Weiyun and Gao, Zhangwei and Gu, Lixin and Pu, Hengjun and Cui, Long and Wei, Xingguang and Liu, Zhaoyang and Jing, Linglin and Ye, Shenglong and Shao, Jie and others},
  journal={arXiv preprint arXiv:2508.18265},
  year={2025}
}

@article{wu2026activemem,
  title={ActiveMem: Dynamic Latent Memory Trees for Long-Horizon Agents},
  author={Wu, Song-Li and Wang, Jingyi and Du, Zhaocheng and Gan, Weinan},
  journal={arXiv preprint arXiv:2609.33244},
  year={2026}
}

@article{wiedmann2025finevision,
  title={Finevision: Open data is all you need},
  author={Wiedmann, Luis and Zohar, Orr and Mahla, Amir and Wang, Xiaohan and Li, Rui and Frere, Thibaud and von Werra, Leandro and Gosthipaty, Aritra Roy and Marafioti, Andr{\'e}s},
  journal={arXiv preprint arXiv:2510.17269},
  year={2025}
}

@inproceedings{chen2025revisiting,
  title={Revisiting referring expression comprehension evaluation in the era of large multimodal models},
  author={Chen, Jierun and Wei, Fangyun and Zhao, Jinjing and Song, Sizhe and Wu, Bohuai and Peng, Zhuoxuan and Chan, S-H Gary and Zhang, Hongyang},
  booktitle={2025 IEEE/CVF Conference on Computer Vision and Pattern Recognition Workshops (CVPRW)},
  pages={513--524},
  year={2025},
  organization={IEEE}
}

@article{yan2026act,
  title={Act wisely: Cultivating meta-cognitive tool use in agentic multimodal models},
  author={Yan, Shilin and Tong, Jintao and Xue, Hongwei and Tang, Xiaojun and Wang, Yangyang and Shi, Kunyu and Zhang, Guannan and Li, Ruixuan and Zou, Yixiong},
  journal={arXiv preprint arXiv:2604.08545},
  year={2026}
}

@inproceedings{song2026codedance,
  title={Codedance: A dynamic tool-integrated mllm for executable visual reasoning},
  author={Song, Qi and Li, Honglin and Yu, Yingchen and Zhou, Haoyi and Yang, Lin and Bai, Song and She, Qi and Huang, Zilong and Zhao, Yunqing},
  booktitle={Proceedings of the IEEE/CVF Conference on Computer Vision and Pattern Recognition},
  pages={19186--19195},
  year={2026}
}

@inproceedings{wang2026adatooler,
  title={Adatooler-v: Adaptive tool-use for images and videos},
  author={Wang, Chaoyang and Feng, Kaituo and Chen, Dongyang and Wang, Zhongyu and Li, Zhixun and Gao, Sicheng and Meng, Meng and Zhou, Xu and Zhang, Manyuan and Shang, Yuzhang and others},
  booktitle={Findings of the Association for Computational Linguistics: ACL 2026},
  pages={18058--18072},
  year={2026}
}

@article{zhao2026pyvision,
  title={PyVision-RL: Forging open agentic vision models via RL},
  author={Zhao, Shitian and Lin, Shaoheng and Li, Ming and Zhang, Haoquan and Peng, Wenshuo and Zhang, Kaipeng and Wei, Chen},
  journal={arXiv preprint arXiv:2602.20739},
  year={2026}
}

@article{wang2026beacon,
  title={Beacon: Knowing when and how to perform agentic visual reasoning},
  author={Wang, Qixun and Shi, Yang and Cheng, Letian and Zhang, Zhuoran and He, Yan and Tang, Yuqi and Zhang, Qi and Yu, Xinlei and Chen, Ruizhe and Xu, Tianrun and others},
  journal={arXiv preprint arXiv:2607.28595},
  year={2026}
}

@article{kadavath2022language,
  title={Language models (mostly) know what they know},
  author={Kadavath, Saurav and Conerly, Tom and Askell, Amanda and Henighan, Tom and Drain, Dawn and Perez, Ethan and Schiefer, Nicholas and Hatfield-Dodds, Zac and DasSarma, Nova and Tran-Johnson, Eli and others},
  journal={arXiv preprint arXiv:2207.05221},
  year={2022}
}

@article{wu2026codeskill,
  title={CodeSkill: Latent Skill Abstraction for Long-Horizon Code Agents},
  author={Wu, Song-Li and Wang, Jingyi and Du, Zhaocheng and Gan, Weinan and Liu, Weiwen},
  journal={arXiv preprint arXiv:2609.33243},
  year={2026}
}

@article{burns2022discovering,
  title={Discovering latent knowledge in language models without supervision},
  author={Burns, Collin and Ye, Haotian and Klein, Dan and Steinhardt, Jacob},
  journal={arXiv preprint arXiv:2212.03827},
  year={2022}
}

@inproceedings{li2025adaptive,
  title={Adaptive tool use in large language models with meta-cognition trigger},
  author={Li, Wenjun and Li, Dexun and Dong, Kuicai and Zhang, Cong and Zhang, Hao and Liu, Weiwen and Wang, Yasheng and Tang, Ruiming and Liu, Yong},
  booktitle={Proceedings of the 63rd Annual Meeting of the Association for Computational Linguistics (Volume 1: Long Papers)},
  pages={13346--13370},
  year={2025}
}

@article{wang2026grpo,
  title={GRPO-VPS: Enhancing Group Relative Policy Optimization with Verifiable Process Supervision for Effective Reasoning},
  author={Wang, Jingyi and Zhu, Lei and Weng, Tengjin and Wu, Song-Li and Tan, Haochen and Chen, Jierun and Tao, Chaofan and Bai, Haoli and Hou, Lu and Shang, Lifeng and others},
  journal={arXiv preprint arXiv:2604.20659},
  year={2026}
}

@article{cheng2026model,
  title={Model-Adaptive Tool Necessity Reveals the Knowing-Doing Gap in LLM Tool Use},
  author={Cheng, Yize and Fan, Chenrui and JafariRaviz, Mahdi and Rezaei, Keivan and Feizi, Soheil},
  journal={arXiv preprint arXiv:2605.14038},
  year={2026}
}

@article{sun2026llm,
  title={LLM Agents Already Know When to Call Tools--Even Without Reasoning},
  author={Sun, Chung-En and Liu, Linbo and Yan, Ge and Wang, Zimo and Weng, Tsui-Wei},
  journal={arXiv preprint arXiv:2605.09252},
  year={2026}
}

@article{wu2026call,
  title={To Call or Not to Call: A Framework to Assess and Optimize LLM Tool Calling},
  author={Wu, Qinyuan and Das, Soumi and Amani, Mahsa and Nag, Arijit and Lee, Seungeon and Gummadi, Krishna P and Ravichander, Abhilasha and Zafar, Muhammad Bilal},
  journal={arXiv preprint arXiv:2605.00737},
  year={2026}
}

@article{chen2026babyvision,
  title={Babyvision: Visual reasoning beyond language},
  author={Chen, Liang and Xie, Weichu and Liang, Yiyan and He, Hongfeng and Zhao, Hans and Yang, Zhibo and Huang, Zhiqi and Wu, Haoning and Lu, Haoyu and Bao, Yiping and others},
  journal={arXiv preprint arXiv:2601.06521},
  year={2026}
}

@inproceedings{hong2026deepeyesv2,
  title={Deepeyesv2: Toward agentic multimodal model},
  author={Hong, Jack and Zhao, Chenxiao and Zhu, ChengLin and Lu, Weiheng and Xu, Guohai},
  booktitle={International Conference on Learning Representations},
  volume={2026},
  pages={114851--114872},
  year={2026}
}

@article{bai2025qwen3,
  title={Qwen3-vl technical report},
  author={Bai, Shuai and Cai, Yuxuan and Chen, Ruizhe and Chen, Keqin and Chen, Xionghui and Cheng, Zesen and Deng, Lianghao and Ding, Wei and Gao, Chang and Ge, Chunjiang and others},
  journal={arXiv preprint arXiv:2511.21631},
  year={2025}
}

@inproceedings{zhang2026vipact,
  title={Vipact: Visual-perception enhancement via specialized vlm agent collaboration and tool-use},
  author={Zhang, Zhehao and Rossi, Ryan A and Yu, Tong and Dernoncourt, Franck and Zhang, Ruiyi and Gu, Jiuxiang and Kim, Sungchul and Chen, Xiang and Wang, Zichao and Lipka, Nedim},
  booktitle={Proceedings of the AAAI Conference on Artificial Intelligence},
  volume={40},
  number={43},
  pages={36536--36546},
  year={2026}
}

@inproceedings{wang2025divide,
  title={Divide, conquer and combine: A training-free framework for high-resolution image perception in multimodal large language models},
  author={Wang, Wenbin and Ding, Liang and Zeng, Minyan and Zhou, Xiabin and Shen, Li and Luo, Yong and Yu, Wei and Tao, Dacheng},
  booktitle={Proceedings of the AAAI Conference on Artificial Intelligence},
  volume={39},
  number={8},
  pages={7907--7915},
  year={2025}
}

@misc{xai2024realworldqa,
  author       = {{xAI}},
  title        = {{RealWorldQA}},
  year         = {2024},
  howpublished = {\url{https://huggingface.co/datasets/xai-org/RealworldQA}},
  note         = {A benchmark for evaluating real-world spatial understanding}
}

@article{su2026agentvista,
  title={Agentvista: Evaluating multimodal agents in ultra-challenging realistic visual scenarios},
  author={Su, Zhaochen and Gao, Jincheng and Guo, Hangyu and Liu, Zhenhua and Zhang, Lueyang and Geng, Xinyu and Huang, Shijue and Xia, Peng and Jiang, Guanyu and Wang, Cheng and others},
  journal={arXiv preprint arXiv:2602.23166},
  year={2026}
}

@article{li2024seed,
  title={Seed-bench-2-plus: Benchmarking multimodal large language models with text-rich visual comprehension},
  author={Li, Bohao and Ge, Yuying and Chen, Yi and Ge, Yixiao and Zhang, Ruimao and Shan, Ying},
  journal={arXiv preprint arXiv:2404.16790},
  year={2024}
}

@inproceedings{qiao2025we,
  title={We-math: Does your large multimodal model achieve human-like mathematical reasoning?},
  author={Qiao, Runqi and Tan, Qiuna and Dong, Guanting and MinhuiWu, MinhuiWu and Sun, Chong and Song, Xiaoshuai and Wang, Jiapeng and Gongque, Zhuoma and Lei, Shanglin and Zhang, Yifan and others},
  booktitle={Proceedings of the 63rd Annual Meeting of the Association for Computational Linguistics (Volume 1: Long Papers)},
  pages={20023--20070},
  year={2025}
}

@inproceedings{lu2024mathvista,
  title={Mathvista: Evaluating mathematical reasoning of foundation models in visual contexts},
  author={Lu, Pan and Bansal, Hritik and Xia, Tony and Liu, Jiacheng and Li, Chunyuan and Hajishirzi, Hannaneh and Cheng, Hao and Chang, Kai-Wei and Galley, Michel and Gao, Jianfeng},
  booktitle={International Conference on Learning Representations},
  volume={2024},
  pages={23439--23554},
  year={2024}
}

@article{li2025tir,
  title={Tir-bench: A comprehensive benchmark for agentic thinking-with-images reasoning},
  author={Li, Ming and Zhong, Jike and Zhao, Shitian and Zhang, Haoquan and Lin, Shaoheng and Lai, Yuxiang and Wei, Chen and Psounis, Konstantinos and Zhang, Kaipeng},
  journal={arXiv preprint arXiv:2511.01833},
  year={2025}
}

@inproceedings{fu2024blink,
  title={Blink: Multimodal large language models can see but not perceive},
  author={Fu, Xingyu and Hu, Yushi and Li, Bangzheng and Feng, Yu and Wang, Haoyu and Lin, Xudong and Roth, Dan and Smith, Noah A and Ma, Wei-Chiu and Krishna, Ranjay},
  booktitle={European Conference on Computer Vision},
  pages={148--166},
  year={2024},
  organization={Springer}
}

@inproceedings{zhang2024mathverse,
  title={Mathverse: Does your multi-modal llm truly see the diagrams in visual math problems?},
  author={Zhang, Renrui and Jiang, Dongzhi and Zhang, Yichi and Lin, Haokun and Guo, Ziyu and Qiu, Pengshuo and Zhou, Aojun and Lu, Pan and Chang, Kai-Wei and Qiao, Yu and others},
  booktitle={European Conference on Computer Vision},
  pages={169--186},
  year={2024},
  organization={Springer}
}

@article{wang2024measuring,
  title={Measuring multimodal mathematical reasoning with math-vision dataset},
  author={Wang, Ke and Pan, Junting and Shi, Weikang and Lu, Zimu and Ren, Houxing and Zhou, Aojun and Zhan, Mingjie and Li, Hongsheng},
  journal={Advances in Neural Information Processing Systems},
  volume={37},
  pages={95095--95169},
  year={2024}
}

@article{shao2024deepseekmath,
  title={Deepseekmath: Pushing the limits of mathematical reasoning in open language models},
  author={Shao, Zhihong and Wang, Peiyi and Zhu, Qihao and Xu, Runxin and Song, Junxiao and Bi, Xiao and Zhang, Haowei and Zhang, Mingchuan and Li, YK and Wu, Yang and others},
  journal={arXiv preprint arXiv:2402.03300},
  year={2024}
}
}

\clearpage
\twocolumn[{%
    \centering
    {\Large\bfseries Appendix\par}
    \vspace{1em}
}]

\setcounter{section}{0}
\renewcommand{\thesection}{A.\arabic{section}}
\renewcommand{\theHsection}{supp.\arabic{section}}

\section{Data Composition}
\label{sec:data_collectiong}
\noindent\textbf{Overview.} We collect training examples from publicly available multimodal data sources, including 
Thyme~\cite{zhang2026thyme}, PixMo-Points~\cite{su2026pixel}, RefCOCO~\cite{chen2025revisiting}, FineVision~\cite{wiedmann2025finevision}, MMPR-Tiny~\cite{wang2025internvl3}, and UltraData~\cite{ultradata_rl_2609}.
The resulting candidate pool contains nearly 300K examples spanning visual perception, text and instrument understanding, spatial and symbolic reasoning, and mathematical reasoning. Following trajectory generation and data filtering, we obtain approximately 70K SFT examples and 20K RL examples to establish foundational tool use capabilities and further improve tool invocation selectivity and interaction efficiency, respectively.

\noindent\textbf{Data Composition.} As shown in the figure, we group examples with explicit task labels into four categories: mathematical reasoning, visual perception and grounding, text and instrument understanding, and spatial and symbolic reasoning. Examples from Thyme are reported separately.
\begin{figure}[h]
    \centering
    \includegraphics[width=\columnwidth]{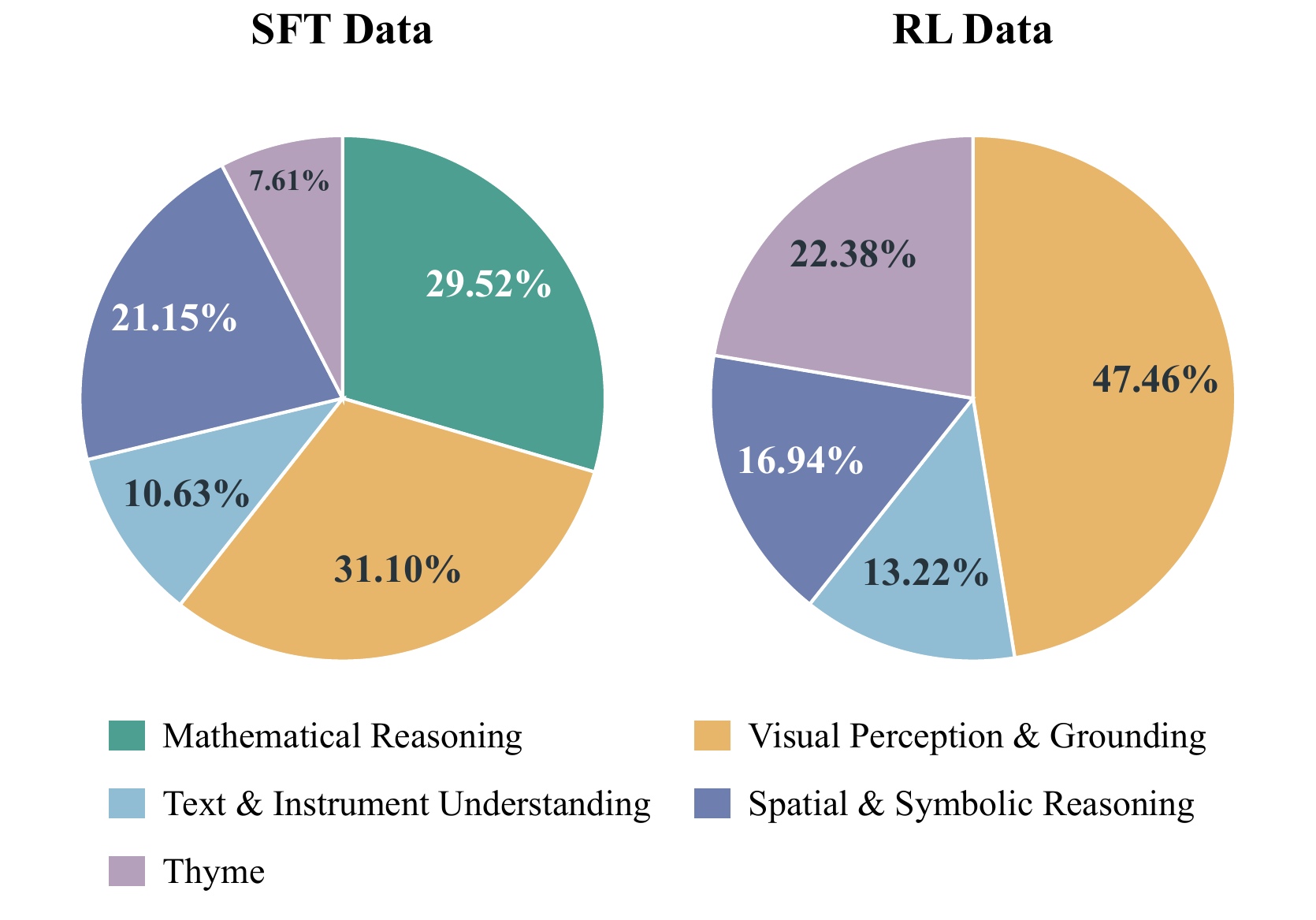}
    \caption{Composition of the SFT and RL training datasets.}
    \label{fig:data_composition}
\end{figure}

\section{Probe Training Details}
\label{sec:probe_training}
\noindent\textbf{Data Collection and Annotation.}
We construct tool-necessity labels from multiple rollouts generated without access to tools. For each visual question considered for annotation, we collect eight valid response samples. Questions with at least one correct response are labeled as not requiring tools (\(y=0\)), whereas those answered incorrectly in every trial are labeled as requiring tools (\(y=1\)). The resulting training set contains 1,981 questions, including 993 labeled as not requiring tools and 988 as requiring tools. The evaluation set contains 2,666 questions, with 1,976 and 690 questions in the two categories, respectively. 
These two sets are constructed specifically for training the probe and evaluating the predictive performance. They are separated from the query set used for the probe reliability analysis reported in Table~3 of the main text.

\begin{table*}[t]
\centering
\caption{\textbf{Algorithm comparison on the Qwen3-VL-4B-Thinking backbone.} Results are grouped into perception (top) and reasoning (bottom) panels. \textbf{Avg.~(12)} reports the arithmetic mean across the 12 benchmarks with complete results for all three algorithms.}
\label{tab:algorithm-comparison}
\small
\setlength{\tabcolsep}{7.5pt}
\renewcommand{\arraystretch}{1.05}
\resizebox{\textwidth}{!}{%
\begin{tabular}{llccccccc}
\toprule
\multirow{1}{*}{\textbf{Algorithm}} & \multirow{1}{*}{\textbf{Metric}} & \textbf{V$^*$Bench} & \textbf{HRBench4K} & \textbf{HRBench8K} & \textbf{BabyVision} & \textbf{BLINK} & \textbf{RealWorldQA} & \textbf{SEED-Bench-2+} \\
\midrule
\multirow{4}{*}{GRPO}
 & Acc (\%) $\uparrow$ & 76.43 & 78.00 & 66.00 & 15.90 & 61.86 & 60.98 & 70.79 \\
 & Call Rate (\%) $\downarrow$ & 100.00 & 97.13 & 96.50 & 80.41 & 80.43 & 99.35 & 87.53 \\
 & Calls/Q $\downarrow$ & 2.450 & 1.983 & 2.684 & 4.961 & 1.472 & 1.818 & 1.129 \\
 & Acc/Step (\%) $\uparrow$ & 22.15 & 26.15 & 17.92 & 2.67 & 25.02 & 21.64 & 33.25 \\

\midrule
\multirow{4}{*}{HDPO}
 & Acc (\%) $\uparrow$ & 76.96 & 75.50 & 67.13 & 14.95 & 55.71 & 66.47 & 67.37 \\
 & Call Rate (\%) $\downarrow$ & 94.76 & 82.75 & 85.63 & 59.54 & 66.18 & 86.01 & 65.79 \\
 & Calls/Q $\downarrow$ & 1.241 & 1.070 & 1.209 & 1.126 & 0.743 & 0.984 & 0.730 \\
 & Acc/Step (\%) $\uparrow$ & 34.34 & 36.47 & 30.39 & 7.03 & 31.96 & 33.50 & 38.94 \\
\midrule
\rowcolor{gray!10}
 & Acc (\%) $\uparrow$ & \textbf{77.49} & \textbf{79.75} & \textbf{69.25} & \textbf{16.49} & \textbf{62.02} & \textbf{72.29} & \textbf{71.54} \\
\rowcolor{gray!10}
 & Call Rate (\%) $\downarrow$ & \textbf{6.28} & \textbf{1.13} & \textbf{1.75} & \textbf{4.90} & \textbf{30.30} & \textbf{3.14} & \textbf{2.77} \\
\rowcolor{gray!10}
 & Calls/Q $\downarrow$ & \textbf{0.068} & \textbf{0.025} & \textbf{0.034} & \textbf{0.160} & \textbf{0.408} & \textbf{0.041} & \textbf{0.030} \\
\rowcolor{gray!10}
\multirow{-4}{*}{\textbf{Ours}} & Acc/Step (\%) $\uparrow$ & \textbf{72.55} & \textbf{77.80} & \textbf{66.99} & \textbf{14.22} & \textbf{44.06} & \textbf{69.47} & \textbf{69.44} \\
\midrule[\heavyrulewidth]
\addlinespace[4pt]
\multirow{1}{*}{\textbf{Algorithm}} & \multirow{1}{*}{\textbf{Metric}} & \textbf{MathVerse$_{\mathrm{mini}}$} & \textbf{MathVision$_{\mathrm{mini}}$} & \textbf{MathVista$_{\mathrm{mini}}$} & \textbf{WeMath} & \textbf{TIR-Bench} & \multicolumn{2}{c}{\textbf{Avg.~(12 Benchmarks)}} \\
\midrule
\multirow{4}{*}{GRPO}
 & Acc (\%) $\uparrow$ & 68.81 & 49.67 & 79.80 & 60.00 & 37.43 & \multicolumn{2}{c}{60.47} \\
 & Call Rate (\%) $\downarrow$ & 1.83 & 12.50 & 43.20 & 61.26 & 99.59 & \multicolumn{2}{c}{71.64} \\
 & Calls/Q $\downarrow$ & 0.035 & 0.572 & 0.621 & 0.817 & 5.888 & \multicolumn{2}{c}{2.036} \\
 & Acc/Step (\%) $\uparrow$ & 66.48 & 31.60 & 49.23 & 33.02 & 5.43 & \multicolumn{2}{c}{27.88} \\

\midrule
\multirow{4}{*}{HDPO}
 & Acc (\%) $\uparrow$ & \textbf{70.51} & \textbf{52.30} & 78.70 & 64.67 & 36.70 & \multicolumn{2}{c}{60.58} \\
 & Call Rate (\%) $\downarrow$ & 0.05 & 1.64 & 31.10 & 24.66 & 95.72 & \multicolumn{2}{c}{57.82} \\
 & Calls/Q $\downarrow$ & 0.001 & 0.016 & 0.339 & 0.263 & 1.663 & \multicolumn{2}{c}{0.782} \\
 & Acc/Step (\%) $\uparrow$ & \textbf{70.44} & \textbf{51.48} & 58.78 & 51.20 & 13.78 & \multicolumn{2}{c}{38.19} \\
\midrule
\rowcolor{gray!10}
 & Acc (\%) $\uparrow$ & 69.09 & 50.99 & \textbf{80.10} & \textbf{66.67} & \textbf{37.75} & \multicolumn{2}{c}{\textbf{62.79}} \\
\rowcolor{gray!10}
 & Call Rate (\%) $\downarrow$ & \textbf{0.00} & \textbf{0.00} & \textbf{5.30} & \textbf{0.00} & \textbf{60.33} & \multicolumn{2}{c}{\textbf{9.66}} \\
\rowcolor{gray!10}
 & Calls/Q $\downarrow$ & \textbf{0.000} & \textbf{0.000} & \textbf{0.081} & \textbf{0.000} & \textbf{1.370} & \multicolumn{2}{c}{\textbf{0.185}} \\
\rowcolor{gray!10}
    \multirow{-4}{*}{\textbf{Ours}} & Acc/Step (\%) $\uparrow$ & 69.09 & 50.99 & \textbf{74.10} & \textbf{66.67} & \textbf{15.93} & \multicolumn{2}{c}{\textbf{57.61}} \\
\bottomrule
\end{tabular}
}
\end{table*}

\begin{table*}[t]
\centering
\caption{
\textbf{Per-benchmark parameter ablation results.}
The default configuration and evaluation protocol follow
Table~\ref{tab:hyperparameter-avg}.
Acc, Call Rate, and Acc/Step are percentages;
Calls/Q denotes the average number of tool calls per query.
For each benchmark,
$\mathrm{Acc/Step}=\mathrm{Acc}/(1+\mathrm{Calls/Q})$.
TIR-Bench Acc corresponds to its partial-credit Overall Score.
Shading denotes the default configuration.
}
\label{tab:hyperparameter-detail}
\small
\setlength{\tabcolsep}{5pt}
\renewcommand{\arraystretch}{1.12}
\resizebox{0.75\textwidth}{!}{%
\begin{tabular}{@{}lrrrrrrrr@{}}
\toprule
& \multicolumn{4}{c}{\textbf{TIR-Bench}}
& \multicolumn{4}{c}{\textbf{BabyVision}} \\
\cmidrule(lr){2-5}\cmidrule(l){6-9}
Configuration
& Acc $\uparrow$
& Call Rate $\downarrow$
& Calls/Q $\downarrow$
& Acc/Step $\uparrow$
& Acc $\uparrow$
& Call Rate $\downarrow$
& Calls/Q $\downarrow$
& Acc/Step $\uparrow$ \\
\midrule
\rowcolor[gray]{0.94}
\textbf{Ours (default)}
& 37.75 & 60.33 & 1.370 & 15.93
& 16.49 & 4.90 & 0.160 & 14.22 \\
\addlinespace[3pt]
$\lambda_{\mathrm{adh}}=0$
& 37.31 & 99.75 & 4.500 & 6.78
& 17.33 & 89.95 & 3.652 & 3.73 \\
$\lambda_{\mathrm{adh}}=0.4$
& 37.86 & 62.72 & 1.986 & 12.68
& 14.69 & 4.90 & 0.193 & 12.31 \\
\addlinespace[3pt]
$\lambda_{\mathrm{eff}}=0$
& 37.16 & 64.44 & 2.367 & 11.04
& 16.33 & 38.14 & 1.196 & 7.44 \\
$\lambda_{\mathrm{eff}}=0.2$
& 36.58 & 66.75 & 1.457 & 14.89
& 17.53 & 10.57 & 0.312 & 13.36 \\
$\lambda_{\mathrm{eff}}=0.4$
& 37.32 & 64.86 & 1.399 & 15.56
& 14.95 & 12.37 & 0.379 & 10.84 \\
\addlinespace[3pt]
$\theta=0.2$
& 34.06 & 49.63 & 0.658 & 20.55
& 16.24 & 10.05 & 0.180 & 13.76 \\
$\theta=0.8$
& 37.38 & 66.42 & 2.298 & 11.33
& 16.75 & 35.05 & 1.059 & 8.13 \\
\midrule
& \multicolumn{4}{c}{\textbf{HRBench4K}}
& \multicolumn{4}{c}{\textbf{MathVista-MINI}} \\
\cmidrule(lr){2-5}\cmidrule(l){6-9}
Configuration
& Acc $\uparrow$
& Call Rate $\downarrow$
& Calls/Q $\downarrow$
& Acc/Step $\uparrow$
& Acc $\uparrow$
& Call Rate $\downarrow$
& Calls/Q $\downarrow$
& Acc/Step $\uparrow$ \\
\midrule
\rowcolor[gray]{0.94}
\textbf{Ours (default)}
& 79.75 & 1.13 & 0.025 & 77.80
& 80.10 & 5.30 & 0.081 & 74.10 \\
\addlinespace[3pt]
$\lambda_{\mathrm{adh}}=0$
& 78.75 & 99.50 & 1.775 & 28.38
& 78.60 & 65.20 & 2.367 & 23.34 \\
$\lambda_{\mathrm{adh}}=0.4$
& 75.75 & 13.25 & 0.390 & 54.50
& 80.20 & 5.80 & 0.095 & 73.24 \\
\addlinespace[3pt]
$\lambda_{\mathrm{eff}}=0$
& 77.25 & 24.63 & 0.418 & 54.50
& 78.90 & 13.90 & 0.193 & 66.14 \\
$\lambda_{\mathrm{eff}}=0.2$
& 76.75 & 11.00 & 0.165 & 65.88
& 79.40 & 4.90 & 0.060 & 74.91 \\
$\lambda_{\mathrm{eff}}=0.4$
& 78.75 & 10.13 & 0.123 & 70.16
& 78.70 & 4.90 & 0.075 & 73.21 \\
\addlinespace[3pt]
$\theta=0.2$
& 75.25 & 8.13 & 0.100 & 68.41
& 78.80 & 2.20 & 0.025 & 76.88 \\
$\theta=0.8$
& 75.75 & 30.88 & 0.465 & 51.71
& 79.10 & 10.70 & 0.130 & 70.00 \\
\bottomrule
\end{tabular}%
}
\end{table*}

\noindent\textbf{Feature Extraction and Training.}
We freeze the SFT model parameters and use a consistent multimodal input template containing the question, image, and tool descriptions. For each question, we perform a single forward pass to extract the hidden states across all layers at the final prompt token, before response generation begins. Neither generated responses nor ground-truth answers are included in the input. We concatenate the hidden states across all layers and train an \(L_2\)-regularized logistic regression classifier on the resulting features.


\section{Theoretical Analysis of the Advantage Function}
\label{sec:adv_func}
Group-level routing permits independent ablation of the adherence and efficiency terms, as removing either term leaves the other branch's advantage definition unchanged.
Our theoretical analysis focuses on a more substantive requirement: preserving the ordering between correct and incorrect trajectories within each rollout group after introducing auxiliary preferences.
Combining multiple advantage components can produce conflicting optimization signals and interference between objectives, a common concern in reinforcement learning.
In our formulation, the auxiliary terms may penalize outcome-correct trajectories whose tool use is disfavored by the active adherence or efficiency preference.
It is therefore necessary to ensure that these penalties do not outweigh the advantage of correctness.
We show that, under the weights used in \algoname{}, every correct trajectory---including those ineligible for the auxiliary terms---retains a strictly higher final advantage than every incorrect trajectory.

\medskip
\noindent
\textbf{Proposition (Correct--Incorrect Advantage Ordering Preservation).}
Consider a group of trajectories $\mathcal G_g=\{\tau_i\}_{i=1}^{G}$ generated for the same visual query, with binary outcome scores $s_i\in\{0,1\}$. Suppose that the group contains at least one correct trajectory and at least one incorrect trajectory. Following the definitions in the main text, the final advantage is
\begin{equation}
A_i
=
A_i^{\mathrm{out}}
+
z_g A_i^{\mathrm{adh}}
+
(1-z_g) A_i^{\mathrm{eff}},
\end{equation}
where
\begin{equation}
A_i^{\mathrm{out}}
=
\frac{s_i-\bar s_g}
{\operatorname{Std}(s_1,\ldots,s_G)+\epsilon},
\qquad
\epsilon=10^{-6},
\end{equation}
with $z_g\in\{0,1\}$, $\lambda=0.2$, and $\eta=0.1$.
Here, $\operatorname{Std}$ may denote either the population standard deviation, computed with denominator $G$, or the sample standard deviation, computed with denominator $G-1$.

Then, for any pair of trajectories satisfying $s_i=1$ and $s_j=0$,
\begin{equation}
A_i>A_j.
\end{equation}
This statement holds whether or not the correct trajectory $i$ belongs to the eligible set of the active auxiliary branch.

\medskip
\noindent
\textbf{Proof.}
We first derive the outcome-advantage gap, then bound its possible reduction by the auxiliary terms, and finally show that the resulting gap remains strictly positive.

\medskip
\noindent
\textbf{Step 1: Outcome-advantage gap.}
Let $i$ and $j$ be any correct and incorrect trajectories in the same group, respectively. Since their outcome advantages share the same group mean and standard deviation,
\begin{equation}
\begin{aligned}
A_i^{\mathrm{out}}-A_j^{\mathrm{out}}
&=
\frac{(1-\bar s_g)-(0-\bar s_g)}
{\operatorname{Std}(s_1,\ldots,s_G)+\epsilon}\\
&=
\frac{1}
{\operatorname{Std}(s_1,\ldots,s_G)+\epsilon}.
\end{aligned}
\end{equation}

\medskip
\noindent
\textbf{Step 2: Bounding the reduction induced by the auxiliary terms.}
Both eligible sets contain only correct trajectories:
\begin{equation}
\mathcal C_g^{\mathrm{adh}}
\subseteq\{k:s_k=1\},
\qquad
\mathcal C_g^{\mathrm{eff}}
\subseteq\{k:s_k=1\}.
\end{equation}
Consequently, the incorrect trajectory $j$ is excluded from the eligible set of the active branch and receives zero auxiliary advantage. For the correct trajectory $i$, we consider the two branches separately.

For a guided group ($z_g=1$), the adherence advantage is
\begin{equation}
A_i^{\mathrm{adh}}=
\begin{cases}
\lambda(Q_i-\bar Q_g),
& i\in\mathcal C_g^{\mathrm{adh}},\\
0,
& i\notin\mathcal C_g^{\mathrm{adh}}.
\end{cases}
\end{equation}
If $i\in\mathcal C_g^{\mathrm{adh}}$, then $Q_i\in\{0,1\}$ and $\bar Q_g\in[0,1]$, implying
\begin{equation}
A_i^{\mathrm{adh}}
=
\lambda(Q_i-\bar Q_g)
\ge -\lambda.
\end{equation}
If $i\notin\mathcal C_g^{\mathrm{adh}}$, or if the eligible set is empty, the auxiliary advantage is zero and satisfies the same lower bound. Thus, in a guided group,
\begin{equation}
A_i^{\mathrm{adh}}\ge-\lambda,
\qquad
A_j^{\mathrm{adh}}=0.
\end{equation}

For an unguided group ($z_g=0$), the efficiency advantage is
\begin{equation}
A_i^{\mathrm{eff}}=
\begin{cases}
\eta(f_i-\bar f_g),
& i\in\mathcal C_g^{\mathrm{eff}},\\
0,
& i\notin\mathcal C_g^{\mathrm{eff}}.
\end{cases}
\end{equation}
For each eligible trajectory,
\begin{equation}
d_i=\frac{(m_i-n_g)_+}{n_g+1}\ge0,
\qquad
f_i=\frac{1}{1+d_i^2}\in(0,1].
\end{equation}
The mean efficiency score over a nonempty eligible set therefore satisfies $\bar f_g\in(0,1]$. Hence, if $i\in\mathcal C_g^{\mathrm{eff}}$,
\begin{equation}
A_i^{\mathrm{eff}}
=
\eta(f_i-\bar f_g)
\ge-\eta.
\end{equation}
If $i$ is outside the eligible set, or if that set is empty, the auxiliary advantage is zero and again satisfies the same bound. Thus, in an unguided group,
\begin{equation}
A_i^{\mathrm{eff}}\ge-\eta,
\qquad
A_j^{\mathrm{eff}}=0.
\end{equation}

Combining the two branches gives
\begin{equation}
\begin{aligned}
A_i-A_j
&=
A_i^{\mathrm{out}}-A_j^{\mathrm{out}}
+z_g\bigl(A_i^{\mathrm{adh}}-A_j^{\mathrm{adh}}\bigr)\\
&\quad
+(1-z_g)\bigl(A_i^{\mathrm{eff}}-A_j^{\mathrm{eff}}\bigr)\\
&\ge
\frac{1}{\operatorname{Std}(s_1,\ldots,s_G)+\epsilon}\\
&\quad
-z_g\lambda-(1-z_g)\eta\\
&\ge
\frac{1}{\operatorname{Std}(s_1,\ldots,s_G)+\epsilon}\\
&\quad
-\max(\lambda,\eta).
\end{aligned}
\end{equation}
The last inequality follows from $z_g\in\{0,1\}$, since only one auxiliary branch is active in each group.

\medskip
\noindent
\textbf{Step 3: Establishing a strictly positive lower bound.}
Because the group contains both correct and incorrect trajectories, $G\ge2$. Binary scores satisfy $s_k^2=s_k$. Together with $\sum_{k=1}^{G}s_k=G\bar s_g$, this yields
\begin{equation}
\begin{aligned}
\sum_{k=1}^{G}(s_k-\bar s_g)^2
&=
\sum_{k=1}^{G}s_k^2
-2\bar s_g\sum_{k=1}^{G}s_k
+G\bar s_g^2\\
&=
\sum_{k=1}^{G}s_k^2-G\bar s_g^2\\
&=
G\bar s_g-G\bar s_g^2\\
&=
G\bar s_g(1-\bar s_g).
\end{aligned}
\end{equation}

Under either standard-deviation convention,
\begin{equation}
\begin{aligned}
\operatorname{Std}(s_1,\ldots,s_G)^2
&\le
\frac{1}{G-1}
\sum_{k=1}^{G}(s_k-\bar s_g)^2\\
&=
\frac{G}{G-1}\bar s_g(1-\bar s_g)\\
&\le
2\cdot\frac14
=\frac12.
\end{aligned}
\end{equation}
Here, the final inequality uses
\begin{equation}
\frac{G}{G-1}
=
1+\frac{1}{G-1}
\le2
\end{equation}
and
\begin{equation}
\bar s_g(1-\bar s_g)
=
\frac14-\left(\bar s_g-\frac12\right)^2
\le\frac14.
\end{equation}
Therefore,
\begin{equation}
\operatorname{Std}(s_1,\ldots,s_G)
\le\frac{1}{\sqrt2}.
\end{equation}

Substituting this bound and the specified parameter values into the result of Step~2 gives
\begin{equation}
\begin{aligned}
A_i-A_j
&\ge
\frac{1}{\operatorname{Std}(s_1,\ldots,s_G)+\epsilon}\\
&\quad
-\max(\lambda,\eta)\\
&\ge
\frac{1}{1/\sqrt2+10^{-6}}-0.2\\
&=
1.21421156\ldots>0.
\end{aligned}
\end{equation}
Thus, $A_i>A_j$ for every correct--incorrect pair within the group. The argument covers correct trajectories both inside and outside the eligible set, as well as empty eligible sets.
\hfill$\square$

\begin{table}[ht]
\centering
\caption{
\textbf{Parameter ablation results averaged across four benchmarks.}
The default configuration uses $\lambda_{\mathrm{adh}}=0.2$,
$\lambda_{\mathrm{eff}}=0.1$, and $\theta=0.5$.
Each variant changes only the indicated training hyperparameter.
Acc, Call Rate, and Calls/Q are macro-averaged over TIR-Bench,
BabyVision, HRBench4K, and MathVista-MINI.
Aggregated Acc/Step is computed as
$\overline{\mathrm{Acc}}/(1+\overline{\mathrm{Calls/Q}})$.
Acc, Call Rate, and Acc/Step are percentages.
Shading denotes the default configuration.
}
\label{tab:hyperparameter-avg}
\small
\setlength{\tabcolsep}{4pt}
\renewcommand{\arraystretch}{1.12}
\resizebox{\columnwidth}{!}{%
\begin{tabular}{@{}lrrrr@{}}
\toprule
Configuration
& Acc $\uparrow$
& Call Rate $\downarrow$
& Calls/Q $\downarrow$
& Acc/Step $\uparrow$ \\
\midrule
\rowcolor[gray]{0.94}
\textbf{Ours (default)}
& 53.52 & 17.91 & 0.409 & 37.99 \\
\midrule
\multicolumn{5}{@{}l}{\textit{Adherence weight}} \\
$\lambda_{\mathrm{adh}}=0$
& 53.00 & 88.60 & 3.074 & 13.01 \\
$\lambda_{\mathrm{adh}}=0.4$
& 52.13 & 21.67 & 0.666 & 31.29 \\
\midrule
\multicolumn{5}{@{}l}{\textit{Efficiency weight}} \\
$\lambda_{\mathrm{eff}}=0$
& 52.41 & 35.28 & 1.043 & 25.65 \\
$\lambda_{\mathrm{eff}}=0.2$
& 52.57 & 23.30 & 0.498 & 35.08 \\
$\lambda_{\mathrm{eff}}=0.4$
& 52.43 & 23.06 & 0.494 & 35.10 \\
\midrule
\multicolumn{5}{@{}l}{\textit{Probe threshold}} \\
$\theta=0.2$
& 51.09 & 17.50 & 0.241 & 41.17 \\
$\theta=0.8$
& 52.25 & 35.76 & 0.988 & 26.28 \\
\bottomrule
\end{tabular}%
}
\end{table}

\begin{table*}[ht]
\centering
\caption{
\textbf{Per-benchmark comparison of inference-time probe guidance
and CARTER.}
Guided is defined in Table~\ref{tab:direct-probe-inference-avg}.
Acc, Call Rate, and Acc/Step are percentages.
For each benchmark, $\mathrm{Acc/Step}=\mathrm{Acc}/(1+\mathrm{Calls/Q})$.
}
\label{tab:direct-probe-inference-detail}
\small
\setlength{\tabcolsep}{9pt}
\renewcommand{\arraystretch}{1.12}
\resizebox{0.7\textwidth}{!}{%
\begin{tabular}{@{}lcrrrrr@{}}
\toprule
Model
& \shortstack{Inference-time\\probe guidance}
& Guided (\%)
& Acc $\uparrow$
& Call Rate $\downarrow$
& Calls/Q $\downarrow$
& Acc/Step $\uparrow$ \\
\midrule

\multicolumn{7}{l}{\textbf{TIR-Bench}} \\
\midrule
SFT
& No  & --    & 37.43 & 94.57 & 3.853 & 7.71 \\
SFT
& Yes & 25.43 & 35.30 & 85.84 & 3.406 & 8.01 \\
\addlinespace[3pt]
GRPO
& No  & --    & 37.43
& 99.59 & 5.888 & 5.43 \\
GRPO
& Yes & 25.43 & 37.24
& 95.64 & 5.837 & 5.45 \\
\addlinespace[3pt]
\rowcolor[gray]{0.94}
\textbf{CARTER}
& No & -- & \textbf{37.75}
& \textbf{60.33}
& \textbf{1.370}
& \textbf{15.93} \\
\midrule

\multicolumn{7}{l}{\textbf{BabyVision}} \\
\midrule
SFT
& No  & --    & 15.46 & 47.94 & 2.668 & 4.22 \\
SFT
& Yes & 20.88 & \textbf{16.81}
& 41.24 & 2.278 & 5.13 \\
\addlinespace[3pt]
GRPO
& No  & --    & 15.90
& 80.41 & 4.961 & 2.67 \\
GRPO
& Yes & 20.88 & 16.24 & 75.26 & 4.436 & 2.99 \\
\addlinespace[3pt]
\rowcolor[gray]{0.94}
\textbf{CARTER}
& No & -- & 16.49
& \textbf{4.90}
& \textbf{0.160}
& \textbf{14.22} \\
\midrule

\multicolumn{7}{l}{\textbf{HRBench4K}} \\
\midrule
SFT
& No  & --    & 76.75 & 66.88 & 1.214 & 34.67 \\
SFT
& Yes & 78.50 & 74.38 & 27.13 & 0.456 & 51.07 \\
\addlinespace[3pt]
GRPO
& No  & --    & 78.00 & 97.13 & 1.983 & 26.15 \\
GRPO
& Yes & 78.50 & 75.75 & 57.75 & 1.341 & 32.35 \\
\addlinespace[3pt]
\rowcolor[gray]{0.94}
\textbf{CARTER}
& No & --
& \textbf{79.75}
& \textbf{1.13}
& \textbf{0.025}
& \textbf{77.80} \\
\midrule

\multicolumn{7}{l}{\textbf{MathVista-MINI}} \\
\midrule
SFT
& No  & --    & 76.40 & 31.20 & 0.733 & 44.09 \\
SFT
& Yes & 58.00 & 78.60 & 20.20 & 0.526 & 51.51 \\
\addlinespace[3pt]
GRPO
& No  & --    & 79.80 & 43.20 & 0.621 & 49.23 \\
GRPO
& Yes & 58.00 & 78.50 & 30.10 & 0.491 & 52.65 \\
\addlinespace[3pt]
\rowcolor[gray]{0.94}
\textbf{CARTER}
& No & --
& \textbf{80.10}
& \textbf{5.30}
& \textbf{0.081}
& \textbf{74.10} \\
\bottomrule
\end{tabular}%
}
\end{table*}
\begin{table*}[htbp]
\centering
\caption{
\textbf{Training-time learning versus inference-time probe guidance.}
Results cover TIR-Bench, BabyVision, HRBench4K, and MathVista-MINI.
Guided denotes the percentage of evaluation groups assigned direct-reasoning guidance.
Acc, Call Rate, and Calls/Q are macro-averaged; aggregated Acc/Step follows Table~\ref{tab:hyperparameter-avg}.
}
\label{tab:direct-probe-inference-avg}
\small
\setlength{\tabcolsep}{4pt}
\renewcommand{\arraystretch}{1.15}
\resizebox{0.6\linewidth}{!}{%
\begin{tabular}{@{}lcrrrrr@{}}
\toprule
Model
& \shortstack{Inference-time\\probe guidance}
& Guided (\%)
& Acc $\uparrow$
& Call Rate $\downarrow$
& Calls/Q $\downarrow$
& Acc/Step $\uparrow$ \\
\midrule
SFT
& No  & --    & 51.51 & 60.15 & 2.117 & 16.53 \\
SFT
& Yes & 45.70 & 51.27 & 43.60 & 1.667 & 19.23 \\
\addlinespace[3pt]
GRPO
& No  & --    & 52.78
& 80.08 & 3.363 & 12.10 \\
GRPO
& Yes & 45.70 & 51.93 & 64.69 & 3.026 & 12.90 \\
\addlinespace[3pt]
\rowcolor[gray]{0.94}
\textbf{CARTER}
& No & --
& \textbf{53.52}
& \textbf{17.91}
& \textbf{0.409}
& \textbf{37.99} \\
\bottomrule
\end{tabular}%
}
\end{table*}

\begin{figure*}[htbp]
    \centering
    \includegraphics[width=\textwidth,height=0.95\textheight,keepaspectratio]{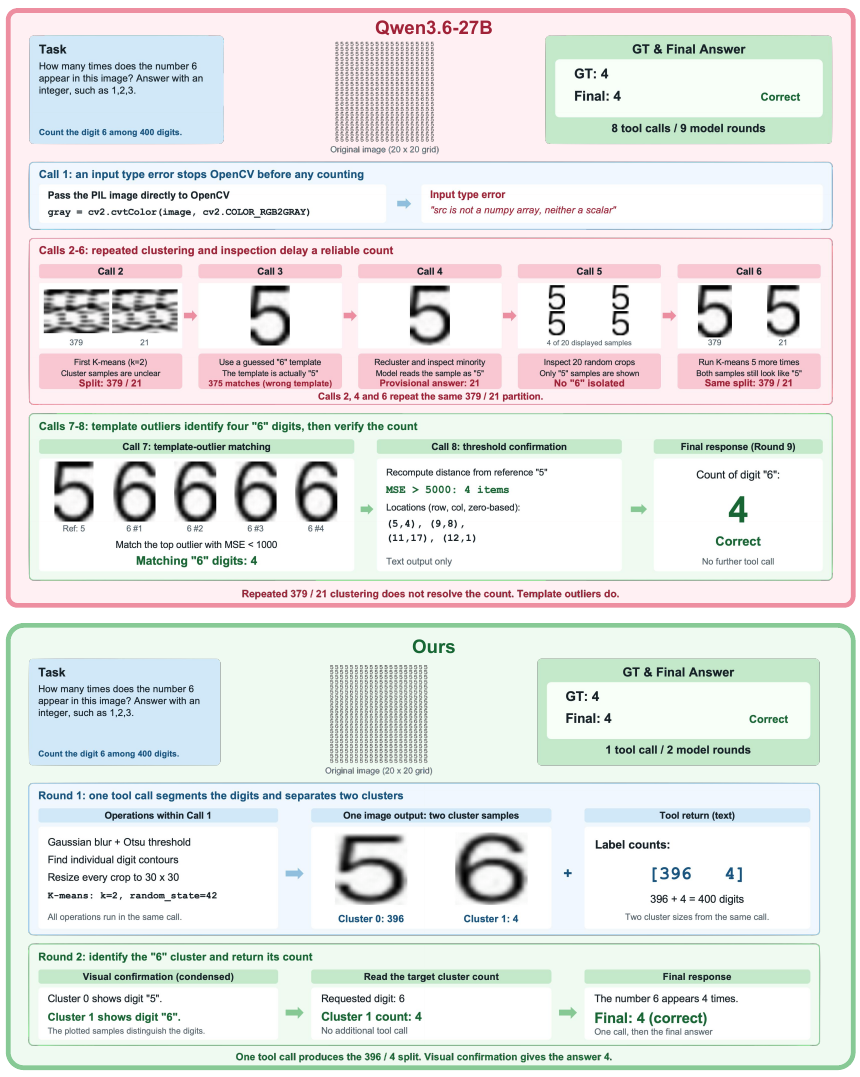}
    \caption{\textbf{Example 1:Redundant Tool Interaction.}}
    \label{fig:TIR_563}
\end{figure*}

\begin{figure*}[htbp]
    \centering
    \includegraphics[width=\textwidth]{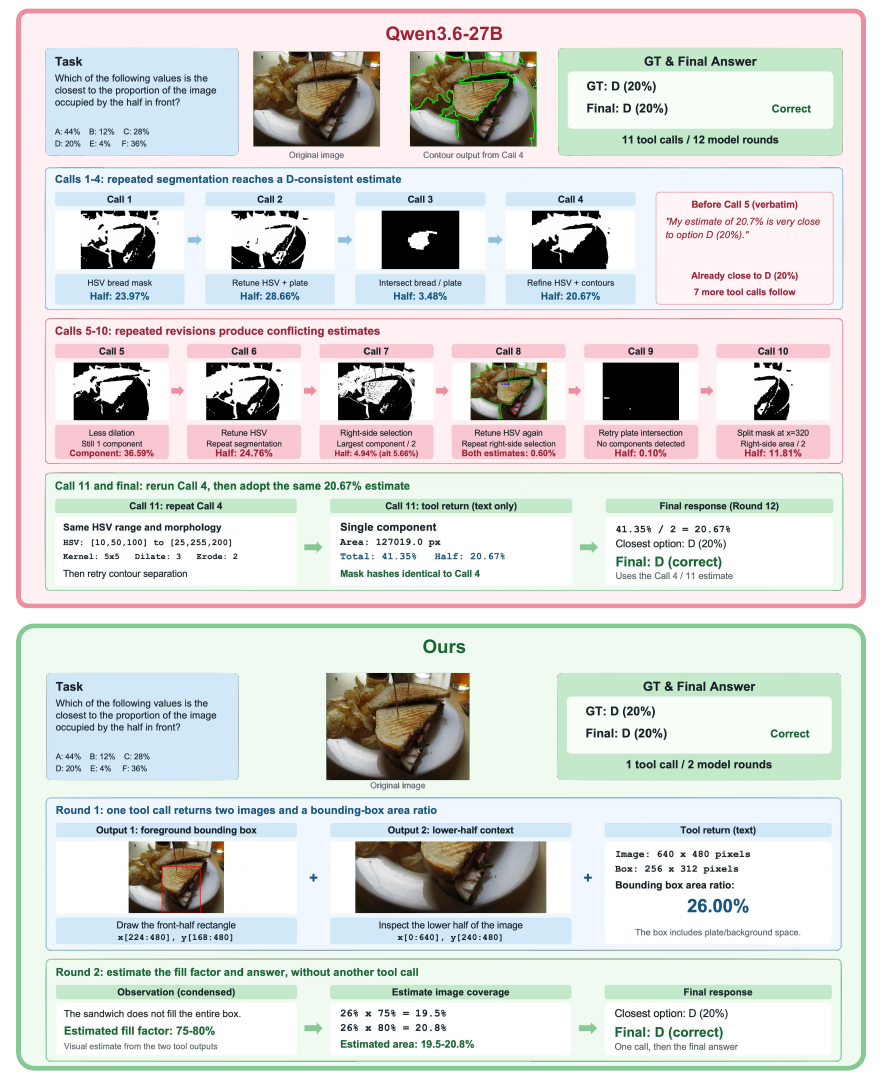}
    \caption{\textbf{Example 2: Redundant Tool Interaction.}}
    \label{fig:TIR_522_turn}
\end{figure*}

\begin{figure*}[htbp]
    \centering
    \includegraphics[width=\textwidth]{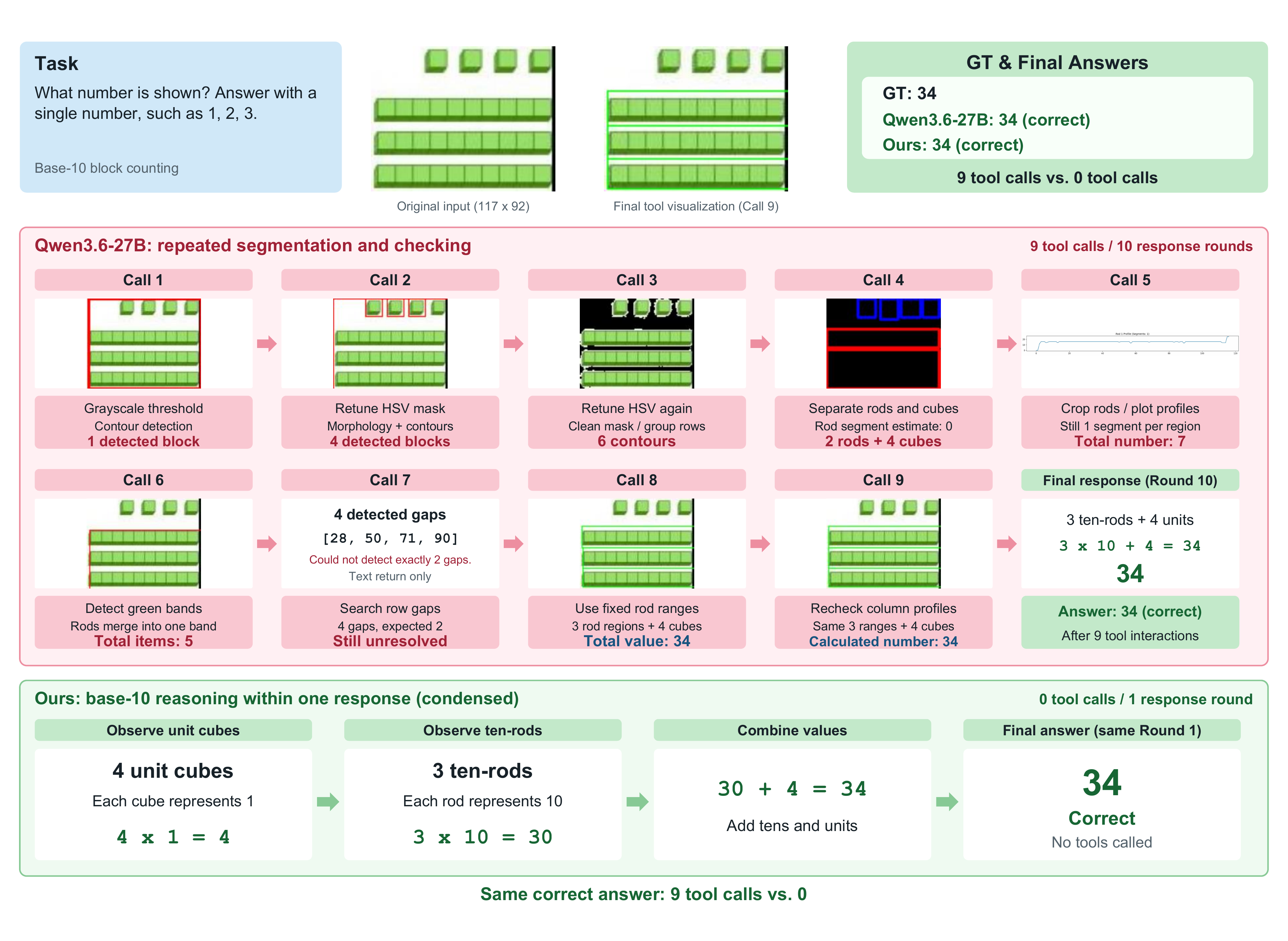}
    \caption{\textbf{Example 3: Unnecessary Tool Invocation and Ours}}
    \label{fig:TIR_343_decision}
\end{figure*}

\begin{figure*}[htbp]
    \centering
    \includegraphics[width=\textwidth]{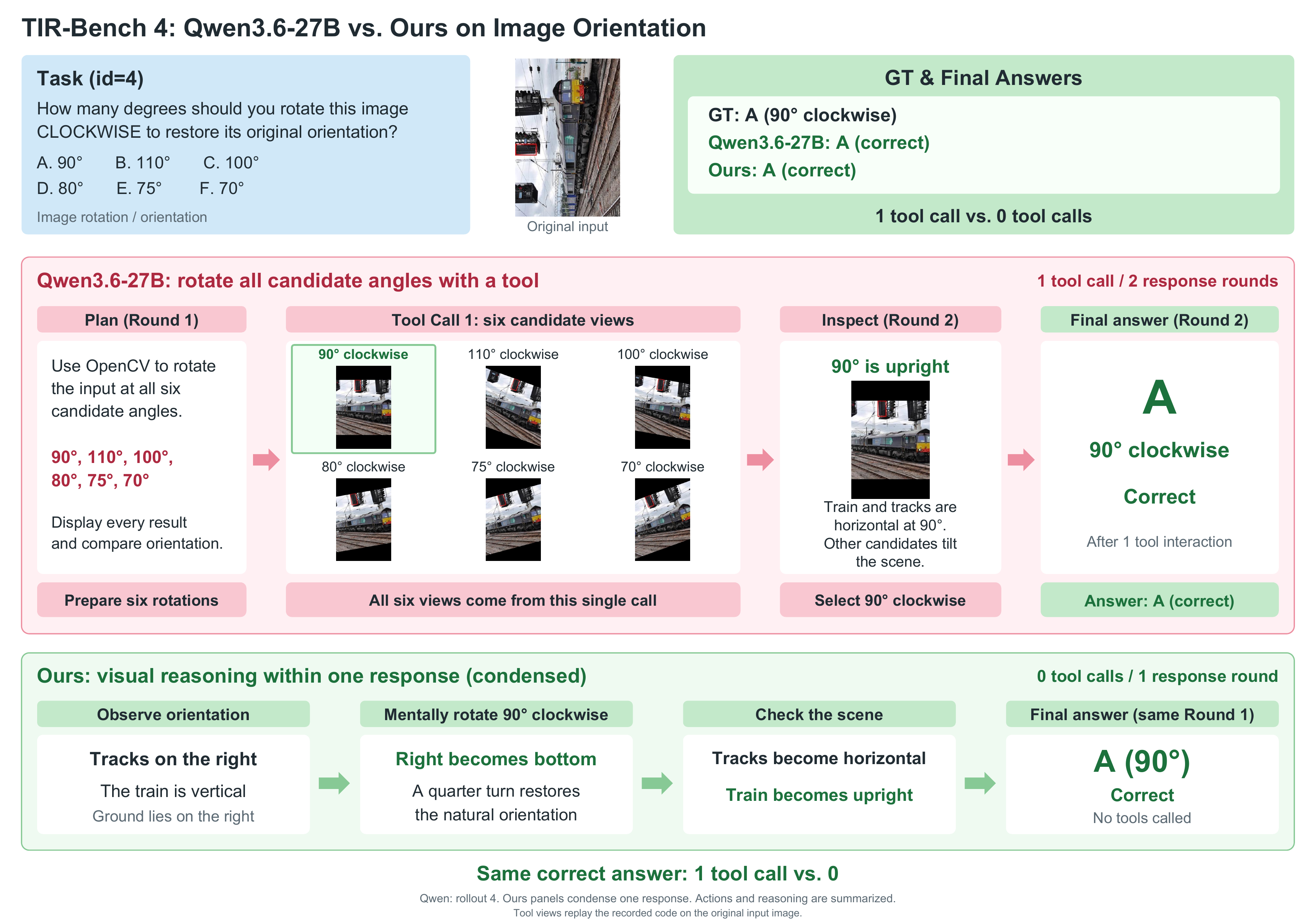}
    \caption{\textbf{Example 4: Unnecessary Tool Invocation and Ours.}}
    \label{fig:TIR_Bench_4_decision}
\end{figure*}

\section{Algorithmic Comparison with Baseline Methods}
\label{sec:algo_level}

We compare our method with GRPO~\cite{shao2024deepseekmath} and HDPO~\cite{yan2026act} using the same SFT model. We provide detailed results in Table~\ref{tab:algorithm-comparison}. Overall, \algoname{} achieves the highest average accuracy of $62.79\%$ with only $0.185$ tool calls per query.

\section{Ablation Studies}
\label{sec:abla_para}
\noindent\textbf{Parameter ablation study.} We conduct parameter ablation experiments on the adherence weight $\lambda_{\mathrm{adh}}\equiv\lambda$, efficiency weight $\lambda_{\mathrm{eff}}\equiv\eta$, and upper probe-score boundary $\theta$. Their default values are $0.2$, $0.1$, and $0.5$, respectively.

The threshold $\theta$ replaces the upper score boundary $0.5$ in the main text's guidance-allocation rule. The lower boundary $10^{-2}$ and intermediate guidance probability $0.5$ remain fixed:
\begin{equation}
P(z_g=1\mid x)=
\begin{cases}
1, & p_\phi(x)\leq10^{-2},\\
0.5, & 10^{-2}<p_\phi(x)<\theta,\\
0, & p_\phi(x)\geq\theta.
\end{cases}
\label{eq:probe-threshold-ablation}
\end{equation}

We train a separate model for each threshold $\theta\in\{0.2,0.5,0.8\}$. All parameter-ablation variants are evaluated on the same queries with tools available.

Tables~\ref{tab:hyperparameter-detail} and~\ref{tab:hyperparameter-avg} report aggregate and per-benchmark parameter ablation results, respectively.
Across the tested settings, average accuracy ranges from $51.09\%$ to $53.52\%$, with the default configuration achieving the highest accuracy and $0.409$ tool calls per query. These results indicate that \algoname{} is relatively insensitive to the tested parameter choices in terms of task accuracy.


\noindent\textbf{Comparison with Inference-Time Probe Guidance.}
We evaluate SFT and GRPO with and without inference-time probe
guidance, while CARTER is evaluated without such guidance.
Guidance is applied only to queries with $p_\phi(x)<0.01$,
using the same direct-reasoning instruction as in the main text.
Tables~\ref{tab:direct-probe-inference-detail} and~\ref{tab:direct-probe-inference-avg} report the results.
Models may still invoke tools on queries receiving direct-reasoning
guidance. CARTER achieves higher average accuracy with fewer calls
per query without inference-time guidance, supporting the effectiveness of learning selective tool-use preferences during training.

\begin{table}[t]
\centering
\caption{\textbf{Total inference time across four benchmarks.}
Time is measured in seconds, and $N$ denotes the number of queries.}
\label{tab:time-cost}
\small
\setlength{\tabcolsep}{4pt}
\begin{tabular}{lrrrr}
\toprule
& & \multicolumn{3}{c}{Inference time ($\downarrow$)} \\
\cmidrule(lr){3-5}
Benchmark & $N$ & GRPO & HDPO & CARTER \\
\midrule
BabyVision & 388 & 6365 & 3118 & \textbf{1846} \\
HRBench4K & 800 & 6667 & 5120 & \textbf{1906} \\
$\text{MathVista}_{\text{mini}}$ & 1000 & 2505 & 2469 & \textbf{2246} \\
TIR-Bench & 1215 & 12766 & 11305 & \textbf{8511} \\
\bottomrule
\end{tabular}
\end{table}
\section{Case Studies}
\label{sec:case_redundant}

We compare reasoning trajectories generated by Qwen3.6-27B and CARTER-4B to illustrate the two forms of tool overuse identified in the main text: unnecessary tool invocation and redundant tool interaction. The examples show both how repeated computations can prolong tool-assisted reasoning and how direct visual reasoning can avoid tool execution altogether.

\noindent\textbf{Redundant Tool Interaction.}
Figures~\ref{fig:TIR_563} and~\ref{fig:TIR_522_turn} illustrate repeated computations within Qwen3.6-27B's tool-assisted trajectories. In the digit-counting example, clustering in calls 2, 4, and 6 repeatedly returns the same 379/21 partition, which does not isolate the target digit. Although the model inspects intermediate results, repeatedly recovering this partition does not resolve the distinction between the target digit and the surrounding distractors. The correct count is obtained only after switching to template-based comparisons, indicating that progress depends on changing the comparison criterion rather than continuing the same clustering procedure. CARTER-4B uses a single call to segment the digits and obtain a 396/4 partition. It then identifies the four-member cluster as the target digit from the displayed samples and reads its count directly from the returned statistics. Its final answer is therefore supported by both the numerical cluster sizes and visual confirmation of the cluster contents, without another tool call.

In the area-estimation example, Qwen3.6-27B obtains an estimate of 20.67\% at the fourth call and already recognizes its agreement with the correct option. Nevertheless, it performs seven additional calls, producing conflicting intermediate estimates before repeating the earlier segmentation procedure and adopting the same 20.67\% result. These additional calls modify the image-processing choices and intermediate measurements, but the estimate ultimately used in the answer was already available at call 4. The trajectory thus returns to an earlier result after several rounds of re-measurement. CARTER-4B uses one call to obtain visual evidence and a bounding-box area ratio of 26.00\%. Since the box also includes background, it estimates a 75--80\% foreground fill factor from the returned images, yielding an image coverage of 19.5--20.8\%. This range supports the correct option of 20\%, allowing the model to complete the answer without another call. The tool provides a geometric reference, and the subsequent reasoning accounts for the difference between the bounding box and the foreground object.

Together, these examples illustrate two patterns of redundant interaction: repeatedly obtaining an uninformative partition and revising measurements before returning to an earlier estimate. CARTER-4B obtains useful evidence through one tool call in each case and completes the solution by interpreting the returned visual and numerical information.

\noindent\textbf{Unnecessary Tool Invocation.}
Figures~\ref{fig:TIR_343_decision} and~\ref{fig:TIR_Bench_4_decision} compare tool-assisted trajectories generated by Qwen3.6-27B with correct direct solutions produced by CARTER-4B. In the block-counting example, Qwen3.6-27B makes nine tool calls involving segmentation and counting. The early calls produce inconsistent intermediate counts as the model adjusts masks, separates image regions, and checks the detected components. The eighth call obtains the correct value, and the ninth checks the same result. CARTER-4B directly recognizes three ten-rods and four unit cubes, applies their corresponding place values, and obtains $3 \times 10 + 4 = 34$ without external computation. The decisive step is identifying the two types of blocks and interpreting their represented values, which CARTER-4B accomplishes from the original image within a single response.

In the image-orientation example, Qwen3.6-27B uses one tool call to generate six candidate rotations and then inspects the transformed images to select the upright view. CARTER-4B instead uses the orientation of the train and tracks in the original image to determine that a $90^\circ$ clockwise rotation restores the scene to its natural orientation. It reasons that the ground and tracks currently on the right should move to the bottom, providing a direct visual basis for the answer. Generating and comparing the six transformed views introduces a tool interaction and an additional response round, while CARTER-4B resolves the orientation from the original spatial cues.

Both examples demonstrate that correct answers can be obtained directly from the original visual input. CARTER-4B reaches the same correct answers while avoiding the external execution and additional response rounds present in Qwen3.6-27B's trajectories. These cases complement the tool-assisted examples by illustrating the value of selecting direct reasoning when the available visual evidence is sufficient.

\section{Inference Time Comparison}
\label{sec:time_cost}

We report the total inference-stage wall-clock time extracted directly from evaluation logs in Table~\ref{tab:time-cost}. The measurement covers model token generation and tool interactions across the queries in each benchmark, while excluding environment initialization, dataset loading, and final answer judging. This complements the tool-call metrics by measuring the runtime of the complete reasoning process, including both direct reasoning and tool-assisted execution.

CARTER achieves the lowest inference time on all four benchmarks. Compared with GRPO, it reduces inference time by 71.00\% on BabyVision, 71.41\% on HRBench4K, 10.34\% on $\text{MathVista}_{\text{mini}}$, and 33.33\% on TIR-Bench. It also consistently outperforms HDPO, with time reductions ranging from 9.03\% to 62.77\%. Summed across the four benchmarks, the total inference time decreases from 28,303 seconds for GRPO and 22,012 seconds for HDPO to 14,509 seconds for CARTER, corresponding to reductions of 48.74\% and 34.09\%, respectively. These results show that the improvements in tool-call efficiency are accompanied by substantial reductions in measured inference time.

\end{document}